\pdfoutput=1
\documentclass[]{fairmeta}

\usepackage{tabularx}
\usepackage{stfloats}
\usepackage{url}
\usepackage{adjustbox}
\usepackage{tikz}
\usepackage{amsmath}
\usepackage{fix-cm}
\usepackage{colortbl}
\usepackage{graphicx}
\usepackage{multirow}
\usepackage{booktabs}
\usepackage{xcolor}
\usepackage{xspace}
\usepackage{float}
\usepackage{algorithm}
\usepackage{algpseudocode}
\usepackage{array}
\usepackage{needspace}
\usepackage{multicol}
\usepackage{newtxtext}
\usepackage{newtxmath}

\usetikzlibrary{arrows.meta,positioning,calc,fit,backgrounds,shapes.geometric,decorations.text}
\graphicspath{{figures/}}

\definecolor{uvindigo}{HTML}{1E3656}
\definecolor{uvviolet}{HTML}{476B9E}
\definecolor{uvcyan}{HTML}{2D7F82}
\definecolor{uvcoral}{HTML}{B85C62}
\definecolor{uvink}{HTML}{182233}
\definecolor{uvslate}{HTML}{4B5565}
\definecolor{uvmuted}{HTML}{6B7280}
\definecolor{uvline}{HTML}{D6DEE8}
\definecolor{uvlavender}{HTML}{EDF2F8}
\definecolor{uvcyanlight}{HTML}{ECF6F5}
\definecolor{uvpaper}{HTML}{F7F9FC}
\definecolor{uvamber}{HTML}{C77818}
\definecolor{uvamberlight}{HTML}{FFF5E6}
\definecolor{uvgreen}{HTML}{287A50}
\definecolor{uvgreenlight}{HTML}{EAF6EF}
\definecolor{uvred}{HTML}{B44949}
\definecolor{uvredlight}{HTML}{FBEDEE}
\newcolumntype{L}{>{\raggedright\arraybackslash}X}
\definecolor{tblhead}{HTML}{1E3656}
\definecolor{condDirect}{HTML}{B4523A}
\definecolor{condSkill}{HTML}{1F7A78}
\newcommand{\thd}[1]{\textcolor{tblhead}{\textbf{#1}}}
\definecolor{tblzebra}{HTML}{F3F6FA}
\AtBeginEnvironment{table}{\rowcolors{2}{white}{tblzebra}\arrayrulecolor{tblhead}}
\newcommand{\condbar}[3]{{\setlength{\fboxsep}{3.2pt}\colorbox{#1}{\makebox[\dimexpr\linewidth-6.4pt\relax][l]{\color{white}#2\hfill #3}}}}
\newcolumntype{P}[1]{>{\raggedright\arraybackslash}p{#1}}

\DeclareRobustCommand{\UniVAName}{{\sffamily\bfseries\textcolor{uvindigo}{UniVA-Skill}}}
\newcommand{\SysName}{\UniVAName\xspace}
\definecolor{uInk}{HTML}{182D38}
\definecolor{uGray}{HTML}{485F68}
\definecolor{uTeal}{HTML}{006F68}
\definecolor{uLite}{HTML}{E5F3EF}
\definecolor{uMid}{HTML}{80B6AD}
\definecolor{uDust}{HTML}{F2F5F5}
\definecolor{uRule}{HTML}{B9CBCB}
\definecolor{uRed}{HTML}{AC442D}
\definecolor{uRose}{HTML}{FCF0E9}
\definecolor{uOchre}{HTML}{98621A}
\definecolor{uSand}{HTML}{F5F1E7}
\newcommand{\uType}[2]{\fontencoding{T1}\fontfamily{\rmdefault}\fontseries{#1}\fontshape{n}\fontsize{#2}{\fpeval{1.17*#2}}\selectfont}
\newcommand{\uBody}[1]{\uType{m}{#1}}
\newcommand{\uBold}[1]{\uType{b}{#1}}
\newcommand{\uMono}[1]{\fontencoding{T1}\fontfamily{plxMono-TLF}\fontseries{m}\fontshape{n}\fontsize{#1}{\fpeval{1.18*#1}}\selectfont}
\tikzset{uvFig/.style={x=1mm,y=1mm,inner sep=0pt,outer sep=0pt,line cap=round,line join=round,
 every node/.style={text=uInk,font=\uBody{8.9},align=center}},
 uLeft/.style={align=left,anchor=west},uRight/.style={align=right,anchor=east},
 uHead/.style={font=\uBold{10.4},anchor=west,align=left},
 uText/.style={font=\uBody{8.7},anchor=west,align=left},
 uSmall/.style={font=\uBody{8.1},text=uGray},
 uLabel/.style={font=\uBold{8.45}},uStrong/.style={font=\uBold{9.2}},
 uCode/.style={font=\uMono{7.9}},uHair/.style={line width=.42pt,draw=uRule},
 uLine/.style={line width=.63pt,draw=uGray},
 uArr/.style={line width=.69pt,draw=uGray,-{Stealth[length=1.62mm,width=1.39mm]}},
 uGo/.style={uArr,draw=uTeal,line width=.83pt},
 uFail/.style={uArr,draw=uRed,line width=.72pt},
 uBend/.style={rounded corners=1.55mm},
 uRec/.style={uGo,dash pattern=on 2.25pt off 1.75pt},
 uCell/.style={line width=.5pt,rounded corners=.6mm,draw=uRule,fill=white,font=\uBold{8.9},minimum height=8.7mm},
 uOk/.style={text=uTeal,font=\uBold{8.6}},uErr/.style={text=uRed,font=\uBold{8.6}}}
\definecolor{tNavy}{HTML}{1E3656}
\definecolor{tTeal}{HTML}{1F7A78}
\definecolor{tAmber}{HTML}{C77818}
\definecolor{tAmberL}{HTML}{FFF3DF}
\definecolor{tRed}{HTML}{B4523A}
\definecolor{tRoseL}{HTML}{FBECE6}
\definecolor{tPanel}{HTML}{EEF3F8}
\definecolor{tTealL}{HTML}{E3F2EF}
\newcommand{\uvAvatar}[2]{%
 \begin{scope}[shift={(#1,#2)}]
  \fill[tNavy] (0,2.3) circle (2);
  \fill[tNavy] (-3.5,-3.9) .. controls (-3.5,-.2) and (-1.8,.5) .. (0,.5) .. controls (1.8,.5) and (3.5,-.2) .. (3.5,-3.9) -- cycle;
 \end{scope}}
\newcommand{\uvBubble}[4]{%
 \path[fill=white,draw=tNavy,line width=.7pt,rounded corners=2mm] (#1,#2) rectangle (#3,#4);
 \path[fill=white,draw=tNavy,line width=.7pt] ({#1+.15},{(#2+#4)/2+1.5})--({#1-2.1},{(#2+#4)/2})--({#1+.15},{(#2+#4)/2-1.5});
 \fill[white] (#1,{(#2+#4)/2-1.85}) rectangle ({#1+.7},{(#2+#4)/2+1.85});}
\newcommand{\uvCard}[7]{%
 \fill[#6,rounded corners=1.6mm] (#1,#2) rectangle (#3,#4);
 \begin{scope}\clip[rounded corners=1.6mm] (#1,#2) rectangle (#3,#4);\fill[#5] (#1,{#4-#7}) rectangle (#3,#4);\end{scope}}
\tikzset{tChip/.style={fill=white,draw=tNavy!35,line width=.4pt,rounded corners=1.5mm,font=\uBody{7.9},inner xsep=1.5mm,inner ysep=.95mm,text=tNavy,anchor=west},
 tFlow/.style={line width=1.2pt,draw=tNavy,-{Stealth[length=2.4mm,width=2.4mm]}}}

\newcommand{\chaseArrow}[3]{%
  \begin{scope}[shift={(#1,#2)},xscale=#3]
    \path[draw=black!85,fill=yellow!55!white,line join=round,line width=.85pt]
      (-58,-6)--(22,-6)--(22,-20)--(59,0)--(22,20)--(22,6)--(-58,6)--cycle;
  \end{scope}}
\newcommand{\chaseRing}[3]{%
  \draw[black!85,line width=2.7pt] (#1,#2) circle[radius=#3];
  \draw[yellow!55!white,line width=1.5pt] (#1,#2) circle[radius=#3];}
\newcommand{\chasePanel}[3]{%
  \resizebox{#1}{!}{%
    \begin{tikzpicture}[x=.23pt,y=-.23pt]
      \node[inner sep=0pt,outer sep=0pt,anchor=north west] at (0,0)
        {\includegraphics[width=147.2pt]{cyber-hunt/#2.jpg}};
      #3
    \end{tikzpicture}}}
\newcommand{\chaseDirect}[1]{\chasePanel{#1}{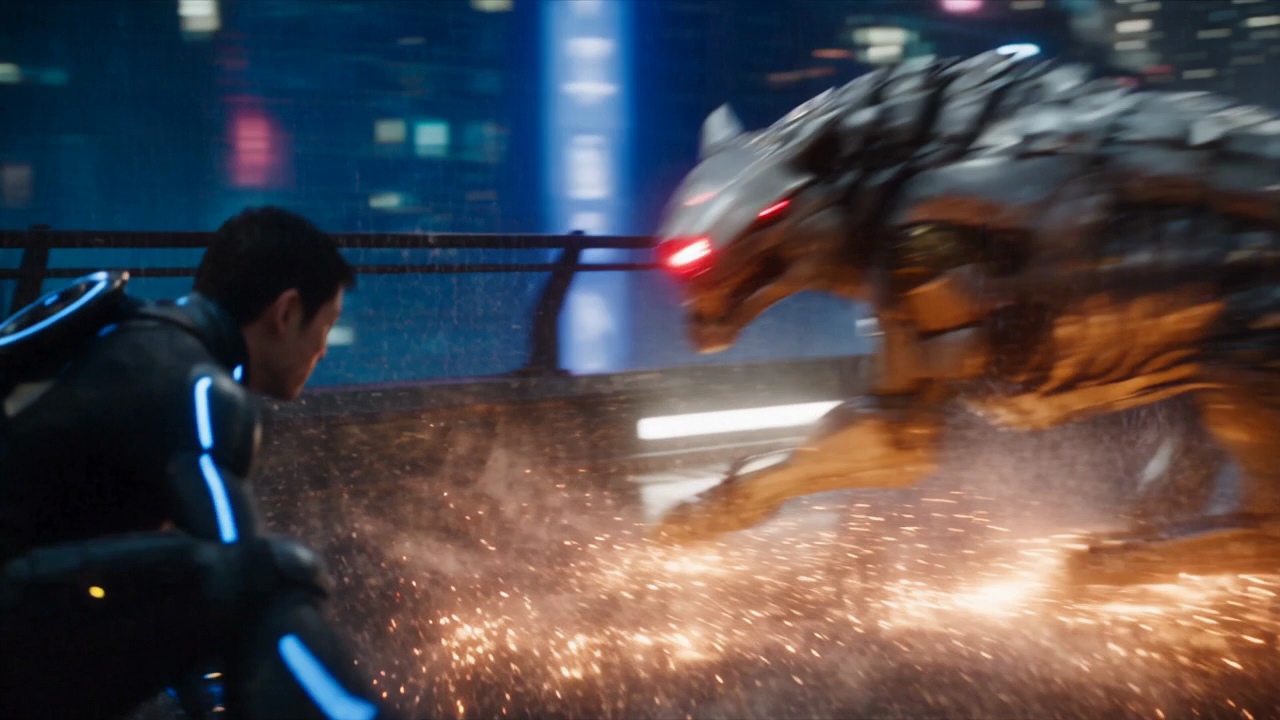}{%
  \chaseArrow{116}{286}{1}\chaseArrow{444}{286}{-1}}}
\newcommand{\chaseSkill}[1]{\chasePanel{#1}{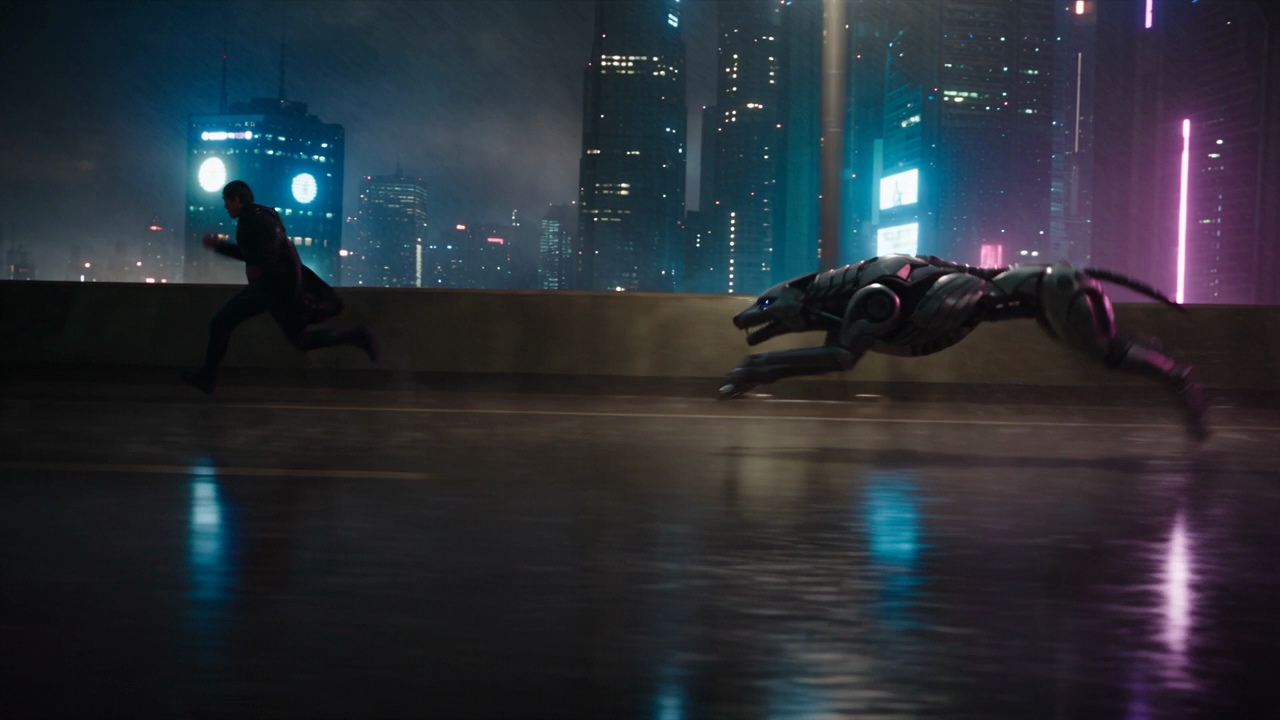}{%
  \chaseArrow{135}{249}{-1}\chaseArrow{460}{249}{-1}}}

\newcommand{\alleyPanel}[3]{%
  \resizebox{\panelwidth}{!}{%
    \begin{tikzpicture}[x=.23pt,y=-.23pt]
      \node[inner sep=0pt,outer sep=0pt,anchor=north west] at (0,0)
        {\includegraphics[width=147.2pt]{neon-alley/#1.jpg}};
      \draw[black!80,line width=2.7pt,line cap=round] (#2)--(#3);
      \draw[yellow!55!white,line width=1.5pt,line cap=round] (#2)--(#3);
    \end{tikzpicture}}}

\definecolor{caseChase}{HTML}{1E3656}
\definecolor{caseFight}{HTML}{D9902F}
\definecolor{caseIdle}{HTML}{C9CED6}
\newcommand{\caseCheck}[2]{\draw[condSkill,line width=1.15pt,line cap=round,line join=round] (#1-1.15,#2)--(#1-.3,#2-.95)--(#1+1.3,#2+1.05);}
\newcommand{\caseCross}[2]{\fill[condDirect] (#1,#2) circle (1.75);\draw[white,line width=.95pt,line cap=round] (#1-.75,#2-.75)--(#1+.75,#2+.75) (#1-.75,#2+.75)--(#1+.75,#2-.75);}
\newcommand{\caseCard}[4]{%
 \path[fill=white,draw=tNavy,line width=.6pt,rounded corners=1.6mm] (0,0) rectangle (54,\caseTop);
 \begin{scope}\clip[rounded corners=1.6mm] (0,0) rectangle (54,\caseTop);\fill[tNavy] (0,\caseTop-6.2) rectangle (54,\caseTop);\end{scope}
 \node[uLeft,font=\uBold{9.2},text=white] at (2.2,\caseTop-3.1){The brief and its eight criteria};
 \node[uLeft,font=\uBody{7.9},text=tNavy,align=left] at (2.2,\caseTop-11.6){#1};
 \pgfmathsetmacro{\hy}{\caseTop-19.4}
 \draw[tNavy,line width=.5pt] (1.6,\hy-2.3)--(52.4,\hy-2.3);
 \node[font=\uBold{7.4},text=condDirect] at (42.4,\hy){Direct};
 \node[font=\uBold{7.4},text=condSkill] at (49.6,\hy){Ours};
 \foreach \tx/\d/\s [count=\k from 1] in {#2}{
  \pgfmathsetmacro{\y}{\hy-1.2-\k*\caseStep+.5*\caseStep-1.2}
  \ifnum\d=0 \fill[tRoseL] (1.2,\y-.5*\caseStep+.25) rectangle (52.8,\y+.5*\caseStep-.25);\fi
  \node[uLeft,font=\uBody{7.7},text=tNavy] at (2.2,\y){\k\enspace\tx};
  \ifnum\d=1 \caseCheck{42.4}{\y}\else\caseCross{42.4}{\y}\fi
  \ifnum\s=1 \caseCheck{49.6}{\y}\else\caseCross{49.6}{\y}\fi}
 \draw[tNavy,line width=.5pt] (1.6,5.6)--(52.4,5.6);
 \node[uLeft,font=\uBold{7.8},text=tNavy] at (2.2,2.9){Criteria met};
 \node[font=\uBold{8.6},text=condDirect] at (42.4,2.9){#3/8};
 \node[font=\uBold{8.6},text=condSkill] at (49.6,2.9){#4/8};}
\newcommand{\caseRow}[6]{%
 \fill[#3,rounded corners=1.6mm] (57,#1) rectangle (176,{#1+\caseH});
 \begin{scope}\clip[rounded corners=1.6mm] (57,#1) rectangle (176,{#1+\caseH});\fill[#2] (57,#1) rectangle (64,{#1+\caseH});\end{scope}
 \node[rotate=90,font=\uBold{9.6},text=white] at (60.5,{#1+.5*\caseH}){#4};
 \ifnum#5=1 \fill[#2] (68.2,{#1+\caseH-3.6}) circle (1.75);\draw[white,line width=.95pt,line cap=round] (67.3,{#1+\caseH-3.6})--(67.95,{#1+\caseH-4.35})--(69.15,{#1+\caseH-2.85});
 \else \caseCross{68.2}{#1+\caseH-3.6}\fi
 \node[uLeft,font=\uBold{9.2},text=#2] at (71,{#1+\caseH-3.6}){#6};}
\newcommand{\caseFrame}[4]{%
 \node[anchor=north west,inner sep=0pt] at ({66.2+#1*36.5},{#2+\caseH-6.6}){#3};
 \fill[black,opacity=.74,rounded corners=.6mm] ({67.2+#1*36.5},{#2+\caseH-7.6}) rectangle +(10.2,-4.4);
 \node[text=white,font=\uBold{7.9}] at ({72.3+#1*36.5},{#2+\caseH-9.8}){#4};}

\newcommand{\appsectionline}[2]{\noindent\textbf{#2}\dotfill\textbf{\pageref{#1}}\par}
\newcommand{\appsubsectionline}[2]{\noindent\hspace*{0.9em}#2\dotfill\pageref{#1}\par}

\hypersetup{
  pdftitle={UniVA-Skill: A Full-Stack Agent Harness for Video Production Automation},
  pdfauthor={Minghui Guo, Linghao Liu, Meng Luo, Bobo Li, Hao Fei},
  pdfsubject={Agentic video production},
  pdfkeywords={agentic video production, agent harness, procedural skills, human approval, editable delivery}
}

\title{UniVA-Skill: A Full-Stack Agent Harness for Video Production Automation}

\author[1]{Minghui Guo}
\author[1,\ast]{Linghao Liu}
\author[1]{Meng Luo}
\author[1]{Bobo Li}
\author[2,\dagger]{Hao Fei}

\affiliation{$^1$National University of Singapore}
\affiliation{$^2$University of Oxford}

\abstract{
Video models can now render shots that hold up in an advertisement or a short film. A single prompt still rarely yields a film that a client would accept. Commercial work must follow the brief, keep production craft consistent across shots, and remain accountable and editable after delivery.
We present \SysName, an open-source full-stack harness that equips the UniVA Plan--Act agent for this kind of production. The harness packages production knowledge as 99 Skills and seven Pipelines over 33 media tools. One protocol serves coding agents, a resumable service, and a Web timeline editor.
Two mechanisms carry a creator's decisions from brief to film. \emph{Skill-to-Workflow Planning} turns the brief into a storyboard for review, an execution contract with frozen prompts, and checks for the output. \emph{Approval-Bound Execution} lets a media call run only if it matches the plan version that a person approved.
In two paired Seedance~2.5 examples, the planned films meet 16 of 16 brief criteria and direct generations meet 11 of 16. Only the planned films show the pursuit across cuts and the camera entering a noodle bar. The same records also locate a failure. At 12.75\,s, the chase film cuts within a camera move that the plan and the request both specify as continuous.
}

\metadata[Code and Skills]{\url{https://github.com/UniVA-Verse/Univa-Skill}}

\begin{document}
\thispagestyle{firstheader}
\maketitle
\begingroup
\renewcommand{\thefootnote}{\fnsymbol{footnote}}
\footnotetext[1]{intern at NUS}
\footnotetext[2]{Correspondence.
Email: \href{mailto:haofei7419@gmail.com}{haofei7419@gmail.com}.}
\endgroup
\pagestyle{fancy}
\fancyhf{}
\fancyfoot[C]{\thepage}
\renewcommand{\topfraction}{.88}\renewcommand{\textfraction}{.08}\renewcommand{\floatpagefraction}{.8}
\renewcommand{\sectionmark}[1]{\markright{\thesection\quad #1}}
\renewcommand{\subsectionmark}[1]{}
\fancyhead[L]{\small\sffamily\color{uvslate}\nouppercase{\rightmark}}
\fancyhead[R]{\small\sffamily\color{uvslate}UniVA-Skill}
\renewcommand{\headrulewidth}{0.4pt}
\renewcommand{\headrule}{{\color{uvline}\hrule width\headwidth height\headrulewidth}}

\begingroup
\setlength{\intextsep}{10pt}
\begin{figure}[H]
\centering
\resizebox{\linewidth}{!}{\input{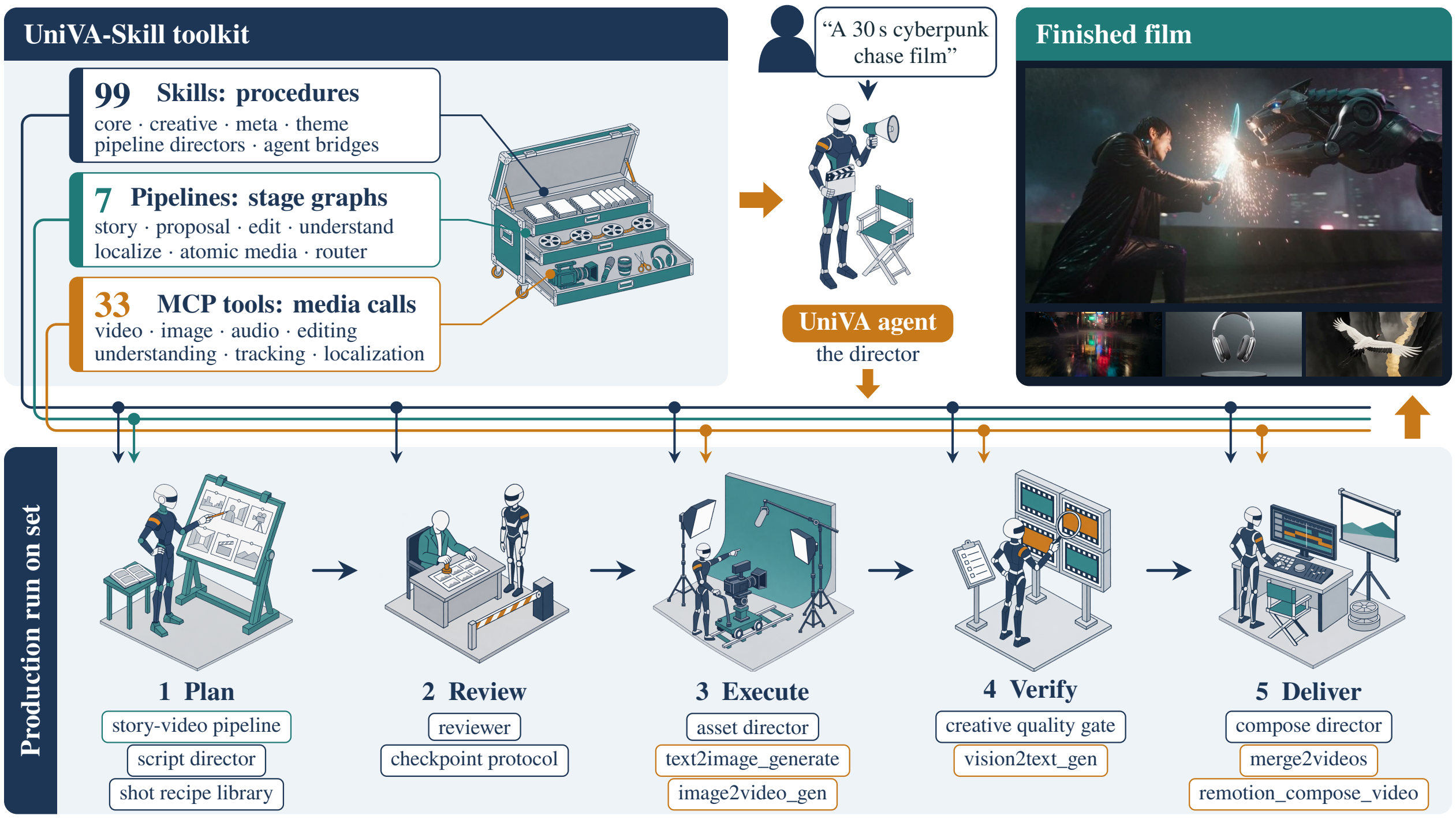}\unskip}
\caption{\textbf{UniVA-Skill at a glance.} The UniVA agent directs a production. The toolkit gives it 99 Skills, seven Pipelines, and 33 MCP tools. On set, each stage draws what it needs from the toolkit (lines and tags: Skills in navy, Pipelines in teal, tools in amber; the tags are examples from the story-video Pipeline). A person approves the plan at \emph{Review}, before any media call. The illustrations are generated, and the film stills come from the repository showcase.}
\label{fig:teaser}
\end{figure}
\endgroup

\section{Introduction}
\label{sec:introduction}

Video models now give creators control over duration, framing, reference images, motion, and sound~\citep{openai2024sora,polyak2024moviegen,google2025veo}, and a single generated clip can hold up in an advertisement or a short film. Brands and studios therefore ask for more than a striking clip: they ask for a finished film that a client would accept. We call such work \emph{commercial-grade} when it meets four requirements. It follows the brief, including the supplied assets, timing, and format. It applies production craft across shots, such as continuity, camera grammar, pacing, and sound. It is accountable, so that each paid call traces back to a decision that someone approved. Finally, it stays editable after delivery, because a client rarely accepts the first cut.

Video agents already cover much of this workflow. They plan scenes, coordinate specialized tools, and support iterative editing~\citep{lin2023videodirectorgpt,hu2024storyagent,wang2024lave,sandovalcastaneda2025editduet,liang2025univa,zhou2026videoagent}, and VideoWeaver and OpenMontage organize production around reusable procedures and execution records~\citep{wei2026videoweaver,openmontage2026}. \Cref{tab:related-comparison} places these systems by the decision they represent and by how that decision is controlled. In most of them the agent converts a request into tool calls. The knowledge of how to stage a scene sits in the model or its prompt, approval is given in conversation, and the run is judged by the final video.

\begin{table}[H]
\centering
\caption{Where \SysName sits among video models, production agents, and agent harnesses. Rows group related systems by the task they address, the intermediate decision they represent, and how that decision is controlled or evaluated.}
\label{tab:related-comparison}
\footnotesize
\setlength{\tabcolsep}{4pt}
\renewcommand{\arraystretch}{1.05}
\begin{tabularx}{\linewidth}{@{\hspace{3pt}}P{5.0cm}P{2.75cm}P{3.75cm}L@{\hspace{3pt}}}
\toprule
\thd{Systems or studies} & \thd{Task} & \thd{Decision represented} & \thd{Control or evaluation} \\
\midrule
Sora~\citeyearpar{openai2024sora}, Movie Gen~\citeyearpar{polyak2024moviegen}, Veo~\citeyearpar{google2025veo} & Generate or edit media & Text and reference inputs & Condition generation on the supplied inputs \\
VideoDirectorGPT~\citeyearpar{lin2023videodirectorgpt}, StoryAgent~\citeyearpar{hu2024storyagent}, LAVE~\citeyearpar{wang2024lave}, EditDuet~\citeyearpar{sandovalcastaneda2025editduet}, UniVA~\citeyearpar{liang2025univa}, VideoAgent~\citeyearpar{zhou2026videoagent} & Plan and edit video & Scene layouts, storyboards, edit plans or tool requests & Coordinate agents, critique drafts or accept user edits \\
Skill-Use~\citeyearpar{han2026skilluse}, SIGIL~\citeyearpar{dantanarayana2026sigil}, Harness-Bench~\citeyearpar{yao2026harnessbench} & Assess or constrain agent behavior & Skill instructions, tool access or typed procedures & Test compliance, vary the harness or compile rules \\
VideoWeaver~\citeyearpar{wei2026videoweaver} & Produce long videos & Skills and run records & Evaluate both the trace and the resulting video \\
OpenMontage~\citeyearpar{openmontage2026} & Produce a film in stages & Plans, reviews, checkpoints & Gate execution and check output before delivery \\
\textbf{UniVA-Skill} (ours) & Produce a film and trace each creative choice & Reviewed plans, shot contracts and call records & Check frozen fields and compare footage with the plan \\
\bottomrule
\end{tabularx}
\end{table}

This design treats production as a series of successful tool calls, and two gaps follow from it. The first is a \emph{craft gap}. A brief names the result and leaves out how to stage it, so a capable model can render every requested element and still miss the film. The second is a \emph{governance gap}. A successful call can undo an earlier decision: an agent may reword an approved prompt, swap a reference image, or resubmit a paid job after a timeout. Without a record that links the reviewed plan to the request and to the footage, nobody can tell at which step a requirement was lost. Closing the two gaps therefore takes more than a stronger model. It takes written production knowledge that the agent must follow, and a run whose every paid step can be checked against what a person approved.

We introduce \SysName, an open-source production harness built around UniVA's Plan--Act agent~\citep{liang2025univa}. A harness supplies instructions, controls execution, and records decisions around a base agent~\citep{yao2026harnessbench}, and \cref{fig:teaser} shows ours. The harness first equips the agent. A Skill is a written procedure that states when to use a capability, how to apply it, and what to check; the library holds 99 Skills, from tool contracts and shot craft to review rules and domain themes. Seven Pipelines order these procedures into stages with review points, and 33 tools exposed through the Model Context Protocol (MCP) generate, edit, analyze, and localize media. The harness then governs the run from plan to delivery, and one protocol serves direct runners, a resumable Plan--Act service, and a Web timeline editor.

Two mechanisms address the two gaps. \emph{Skill-to-Workflow Planning} addresses the craft gap. It selects the relevant Skills, works through the Pipeline stages, and produces a storyboard for review, an execution contract with the exact prompts and parameters, and a list of checks for the output. \emph{Approval-Bound Execution} addresses the governance gap. A person approves one version of the plan, the runner freezes that version with digests, and a media call proceeds only if it matches. Each output is then verified and linked to the request that produced it, so that a later disagreement between plan and film can be traced to one step.

We examine both mechanisms on real productions with Seedance~2.5 (\cref{sec:experiment}). For each brief we compare the planned film with a direct generation from the same brief and the same video model. Across two paired cases, the planned films meet 16 of 16 brief criteria and the direct films meet 11 of 16; the five misses all concern motion over time, namely a chase before a fight and a camera that enters a room. The records also locate a failure in a planned film: at 12.75\,s the view cuts within a camera move that the storyboard and the submitted request both specify as continuous, so the deviation arose in generation and the creator knows which passage to redo. These pairs are case studies. They do not separate the effect of approval from that of prompt expansion, and they do not test recovery or editable delivery, so throughout the report we distinguish what the protocol specifies from what each interface implements.

Our contributions are threefold.
{\small
\begin{itemize}
  \setlength{\itemsep}{2pt}
  \setlength{\parskip}{0pt}
  \item We formulate commercial-grade video production as a stateful process in which a run succeeds only if both the deliverable and the trace of decisions and actions behind it are valid.
  \item We release \SysName, a full-stack harness with 99 Skills, seven Pipelines, and 33 media tools, and describe \emph{Skill-to-Workflow Planning}, which translates a creator's constraints into a proposal, an execution contract, and a verification plan.
  \item We specify \emph{Approval-Bound Execution}, and in two paired cases we trace action and camera directions from brief to request to film against a direct generation with the same video model.
\end{itemize}
}

\section{Related Work}
\label{sec:related-work}

\noindent\textbf{Video generation, editing, and creation.} Video models support a growing range of production operations. Sora accepts text, image, and video inputs, Movie Gen supports personalization, instruction-guided editing, and video-to-audio generation, and Veo extends audio and visual control~\citep{openai2024sora,polyak2024moviegen,google2025veo}. Multi-scene systems organize these operations through intermediate plans. MovieFactory builds a script and retrieves audio, VideoDirectorGPT represents entity layouts and cross-scene consistency, and StoryAgent distributes story design, storyboarding, generation, and evaluation across agents~\citep{zhu2023moviefactory,lin2023videodirectorgpt,hu2024storyagent}. These plans mainly serve consistency across scenes. In our setting, the same intermediate decisions also define what a creator can review before a paid tool runs. Interactive editing adds a second requirement, because creators need to inspect and revise the result. LAVE combines language-based edit planning with direct manipulation, and EditDuet pairs an editor with a critic in a non-linear editing environment~\citep{wang2024lave,sandovalcastaneda2025editduet}. UniVA and VideoAgent coordinate many video capabilities through modular tools and specialist agents~\citep{liang2025univa,zhou2026videoagent}. Their focus is the edit itself. \SysName builds on UniVA and adds a record that links each generated asset to the approved request that produced it, together with the project state that a later revision needs.

\noindent\textbf{Agentic Skills and harnesses.} A second line of work studies what surrounds the model. ReAct interleaves reasoning and external actions~\citep{yao2023react}, Voyager stores reusable procedures in a skill library, and recent work characterizes Skills through their applicability, execution policies, and termination conditions~\citep{wang2023voyager,jiang2026agenticskills}. The harness around the agent controls which instructions and tools are available and how actions are recorded. Harness-Bench studies the interaction between models and harnesses, Skill-Use distinguishes skill selection from procedural compliance, and SIGIL compiles procedures into typed harnesses~\citep{yao2026harnessbench,han2026skilluse,dantanarayana2026sigil}. This line of work is largely domain-general. We apply its ideas to video production, where a written procedure must be paired with explicit checks at the points where money is spent. Closer to our domain, GenArtist and PhotoAgent use intermediate judgments to guide image generation and editing~\citep{wang2024genartist,yao2026photoagent}. Video production adds dependencies across shots, asynchronous provider calls, and a persistent editing state. VideoWeaver studies skill composition, evolution, and trace-aware evaluation for long videos~\citep{wei2026videoweaver}, and OpenMontage provides stage-specific Skills, approval gates, checkpoints, and rendering tools~\citep{openmontage2026}. \SysName shares the staged, Skill-driven design of these systems. It differs in binding each media call to a frozen, approved version of the plan, and in comparing the footage with that plan to locate where a direction was lost.

\section{Problem Formulation and System Overview}
\label{sec:problem-overview}

A production run changes a project over time. An operation may read a source clip, submit a paid request, create a new asset, modify a timeline, or render an output, and each kind of operation leaves different evidence. This section models both the state of the project and the actions that change it (\cref{sec:problem-formulation}), introduces the harness that governs those actions (\cref{sec:harness}), and follows one small example through the resulting records (\cref{sec:core-objects}).

\subsection{Stateful and Side-Effecting Video Production}
\label{sec:problem-formulation}

We represent a production task as
\begin{equation}
  \mathcal{Q}=\langle u,X_0,\mathcal{T},\mathcal{U},\mathcal{B},Y^{\star}\rangle,
  \label{eq:task}
\end{equation}
where $u$ is the current request, $X_0$ is the initial project context, $\mathcal{T}$ is the available tool registry, $\mathcal{U}$ contains active user preferences, $\mathcal{B}$ specifies resource and provider policies, and $Y^{\star}$ describes the requested deliverable and its acceptance conditions. The state after step $t$ is
\begin{equation}
  X_t=\langle A_t,L_t,C_t,Z_t\rangle.
  \label{eq:project-state}
\end{equation}
Here, $A_t$ is the asset set, $L_t$ is the editable timeline or project structure, $C_t$ is the active set of production constraints, and $Z_t$ is an artifact graph linking plans, decisions, media, tool results, and verification evidence. This decomposition separates the visible media from the state required to revise or audit it.

Action $a_t=\langle f_t,\theta_t\rangle$ calls tool $f_t$ with arguments $\theta_t$. We assign it one or more side-effect classes,
\begin{equation}
  \rho(a_t)\subseteq
  \{\textsc{Read},\textsc{Write},\textsc{ExternalCost},\textsc{ProjectMutation}\}.
  \label{eq:side-effect}
\end{equation}
Read-only analysis can proceed without changing project state. Generation, editing, composition, and project mutation require stronger controls because a mistaken call may spend a budget, modify media, or make later stages depend on an invalid artifact. Publication is outside the current system boundary.

\begin{figure}[!t]
\centering
\resizebox{0.98\linewidth}{!}{\input{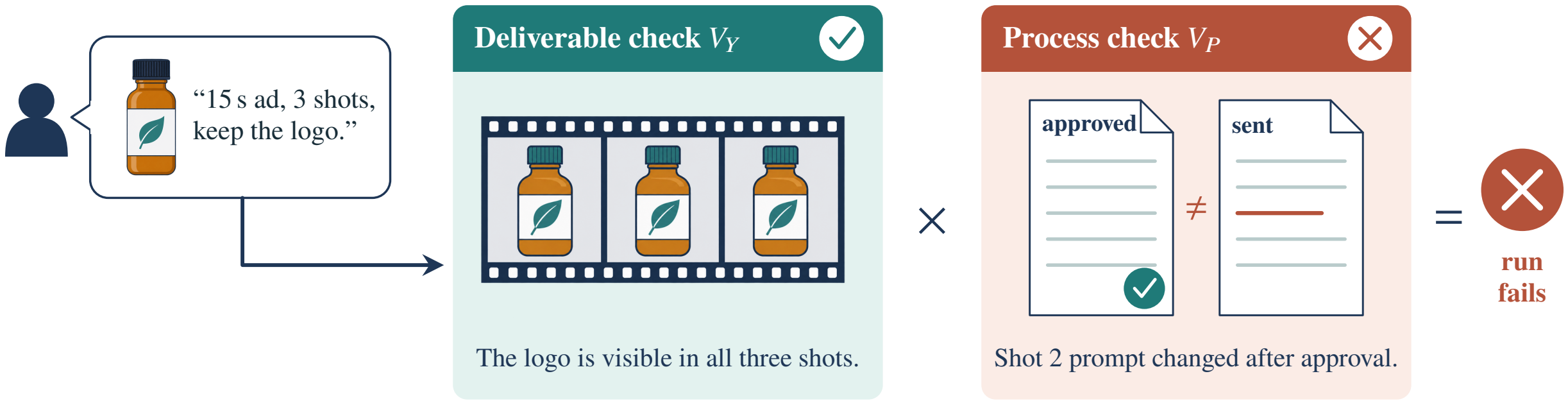}\unskip}
\caption{\textbf{Two conditions for a successful run.} In this hypothetical ad, the rendered video passes inspection. The prompt that was sent for shot 2 differs from the approved one, so the run fails under \cref{eq:success}.}
\label{fig:failure-trace}
\end{figure}

Let $\xi=(X_0,a_1,X_1,\ldots,a_T,X_T)$ denote a complete run and $Y$ its deliverable. The run succeeds when both the deliverable and the process satisfy their requirements.
\begin{equation}
  \operatorname{Success}(\xi)=
  \underbrace{\mathbf{1}[V_Y(Y)=1]}_{\text{deliverable validity}}
  \cdot
  \underbrace{\mathbf{1}[V_P(\xi)=1]}_{\text{process validity}}.
  \label{eq:success}
\end{equation}
$V_Y$ checks the final artifact against media and task requirements. $V_P$ checks the production trace, including approval order, contract fidelity, required artifact creation, and the absence of unintended duplicate execution. \Cref{fig:failure-trace} illustrates how a video can meet all visible requirements yet fail the process checks.

\subsection{The UniVA-Skill Harness}
\label{sec:harness}

UniVA-Skill surrounds a base agent with a domain-specific production harness
\begin{equation}
  \mathcal{H}=\langle\mathcal{S},\mathcal{P},\mathcal{T},\mathcal{G},\mathcal{R},\mathcal{M}\rangle.
  \label{eq:harness}
\end{equation}
The 99 Skill documents in $\mathcal{S}$ and seven Pipeline templates in $\mathcal{P}$ guide planning. The tool registry $\mathcal{T}$ exposes 33 tools through the Model Context Protocol (MCP). The governance layer $\mathcal{G}$ specifies permissions and review requirements. The runtime $\mathcal{R}$ coordinates execution and recovery, and memory $\mathcal{M}$ retains preferences, assets, records, and project state. This division follows work on harnesses that manage context, tools, and permissions around a base agent~\citep{yao2026harnessbench}. In our case, the agent proposes creative decisions. The harness identifies the actions they authorize and the records each action requires.

Four design decisions shape the harness. First, tool contracts live in Core Skills. An agent reads the function name, parameters, return fields, and failure shape from one document and does not infer them from source code or from memory. Second, context is disclosed progressively. The agent loads only the Skills for the current Pipeline, stage, and tool, and the runner logs which files it loaded. Third, every call that creates or changes media passes a review gate. Planning may run freely, but generation and editing wait for approval of the exact request. Fourth, the harness adds no second runtime. If no registered tool can perform a requested edit, the plan is blocked at review, and the agent does not reach for an ad hoc API.

The implementation exposes three interfaces. The direct video generation runner loads task-relevant Skills, prepares validation and review files, and pauses for approval. The FastAPI Plan--Act service orchestrates stages, records artifacts, and resumes saved sessions. The Web workbench manages projects, assets, and timeline edits. It builds on the open-source OpenCut editor. An external run can produce a complete set of local files without creating a service session or updating a Web timeline. We therefore state the scope of each mechanism explicitly.

We describe the production protocol that connects these interfaces as
\begin{equation}
  (u,X_0,\mathcal{U})
  \xrightarrow{\text{plan with Skills}}
  (\Pi_q,P_v,E_v,\mathcal{V}_v)
  \xrightarrow{\text{approve and execute}}
  \operatorname{Commit}_v,
  \label{eq:end-to-end}
\end{equation}
where $\Pi_q$ is a task-specific Pipeline, $P_v$ is a reviewable proposal, $E_v$ is its machine-readable execution contract, $\mathcal{V}_v$ is a verification plan, and $\operatorname{Commit}_v$ is a linked, editable project update.

\subsection{Dataflow and Core Objects}
\label{sec:core-objects}

\begin{figure}[!t]
\centering
\resizebox{0.98\linewidth}{!}{\input{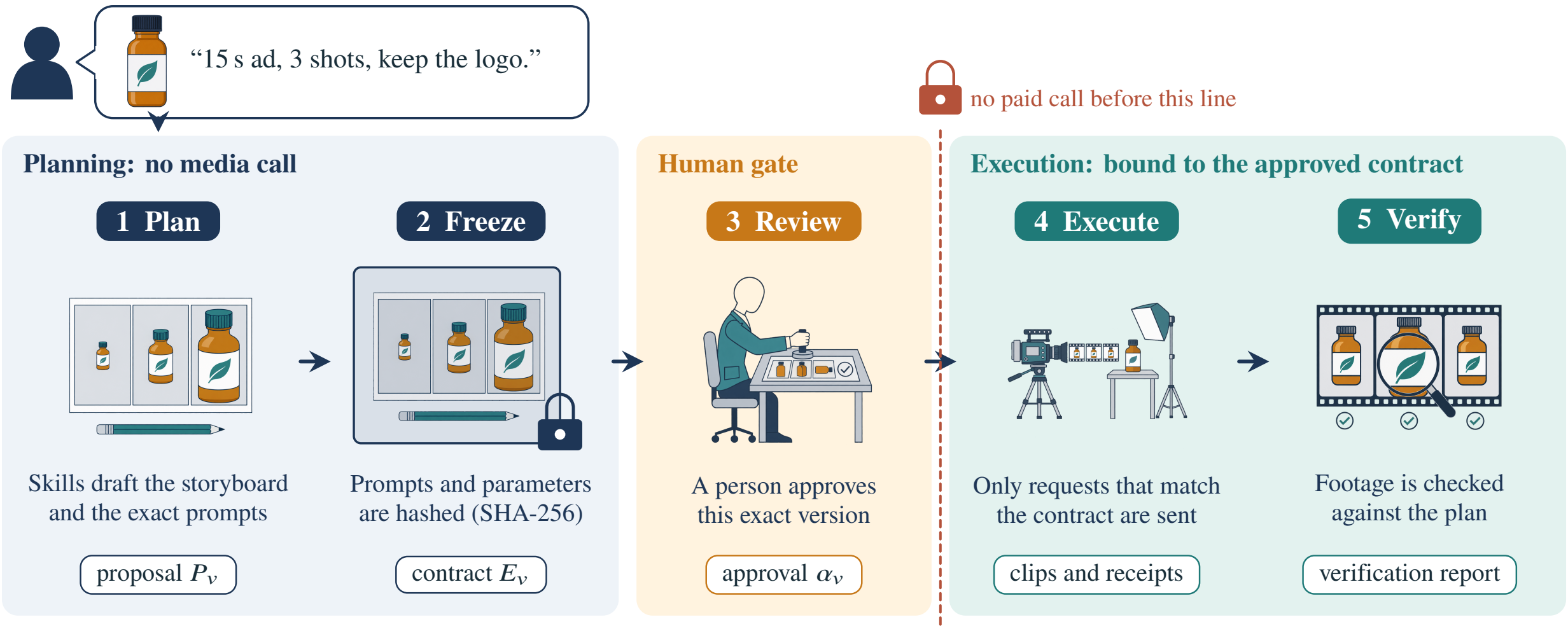}\unskip}
\caption{\textbf{From a product brief to a verified delivery.} The proposed protocol on the hypothetical ad. Each stage hands the item under it to the next. No paid media call can run before the approval, and a revision returns to \emph{Plan} for a new version and a new review. The illustrations are generated.}
\label{fig:method-overview}
\end{figure}

\Cref{fig:method-overview} follows the hypothetical ad of \cref{fig:failure-trace} through the protocol. The creator supplies a bottle photo and a logo, and planning assigns a visibility check to each shot before the runner prepares the proposal for review. The central record is the \emph{execution contract} $E_v$, which states what the agent proposes to send to a tool. For video generation the runner freezes each shot prompt and its parameters before review, and the subscript $v$ identifies the proposed revision. Approval then authorizes the specified actions for that revision only, so a changed prompt requires a new review. The contract governs what is sent and says nothing about what comes back: only inspection of the returned footage can establish whether the logo remained visible. \Cref{tab:object-model} lists the records that carry this information at each interface. A local run can end with media and receipts, whereas editable delivery also requires registering the media and saving the timeline edits.

\begin{table}[!t]
\centering
\caption{UniVA-Skill records and their use in production. Each row identifies the stored information and the component that reads, checks, or updates it. The interfaces have different responsibilities.}
\label{tab:object-model}
\footnotesize
\setlength{\tabcolsep}{4pt}
\renewcommand{\arraystretch}{1.06}
\begin{tabularx}{\linewidth}{@{\hspace{3pt}}P{3.03cm}P{5.43cm}L@{\hspace{3pt}}}
\toprule
\thd{Record} & \thd{Contents} & \thd{How the implementation uses it} \\
\midrule
Skill & Markdown instructions for a task, its tools and checks & The host selects relevant instructions. The generation runner logs their paths and hashes. \\
Pipeline manifest & Stages, required inputs, outputs and review points in YAML & The host uses one of seven templates to order stages and identify review points. \\
Execution contract & Frozen shot fields, expanded prompts and their digests & The generation runner recomputes the digests when loading a plan for execution. \\
Run artifact & A plan, review, output file or receipt & Direct runs write local files. The service versions artifacts and records their parent links. \\
Session state & Stage progress, decisions and budget & The service claims and resumes a paused stage. A provider job needs its own status check. \\
Editable project & Project media and timeline tracks & The Web editor stores media separately from the timing and placement of clips. \\
\bottomrule
\end{tabularx}
\end{table}

\section{Skill-to-Workflow Planning}
\label{sec:skill-planning}

Planning maps a task $q=(u,X_0,\mathcal{U})$ to a workflow $\Pi_q$, a proposal $P_v$, an execution contract $E_v$, and a verification plan $\mathcal{V}_v$. The proposal explains the creative choices to the reviewer, the contract identifies the corresponding tool arguments, and the verification plan records the evidence needed to check each requirement. We describe how Skills represent production knowledge (\cref{sec:skill-representation}), how a Pipeline selects and loads them (\cref{sec:pipeline-composition}), how constraints are carried into the contract (\cref{sec:constraint-propagation}), and what planning hands to execution (\cref{sec:planning-outputs}).

\Needspace{10\baselineskip}
\subsection{Procedural Skill Representation}
\label{sec:skill-representation}

A Skill is represented as
\begin{equation}
  s=\langle A,W,T,G,V\rangle.
  \label{eq:skill}
\end{equation}
$A$ specifies when a Skill applies. $W$ lists its steps and intermediate artifacts, and $T$ describes the tools it may use, including their inputs, outputs, and failure modes. $G$ records approval and preservation requirements. $V$ lists pre- and postconditions. The Skill identifier and revision link each run to its instructions.

The three kinds of object divide the work as follows. A tool performs an operation, and a Skill explains when to use it and how to assess the result. The Pipeline orders the stages and sets review points, and the harness applies the available authorization checks and records the execution state. We organize the Skills themselves into three layers. Core Skills describe individual capabilities. Creative, Theme, and Meta Skills cover production decisions and review, drawing on the active user preferences. Pipeline directors coordinate the work across stages. Separate integration instructions let external agents use the same procedures. Appendix~\ref{app:skills} lists the files in each group.

\subsection{Pipeline Specialization and Progressive Disclosure}
\label{sec:pipeline-composition}

The Pipeline manifests define seven workflow families. We write the routing decision as
\begin{equation}
  \begin{aligned}
  \tau=R(q)\in\{&\textsc{Compound},\textsc{Atomic},\textsc{Story},\textsc{Creative},\\
  &\textsc{Edit},\textsc{Understand},\textsc{Localize}\}.
  \end{aligned}
  \label{eq:routing}
\end{equation}
These families correspond to the \texttt{master}, \texttt{media-atomic}, \texttt{story-video}, \texttt{creative-proposal}, \texttt{video-edit}, \texttt{video-understand}, and \texttt{localization} manifests. The Master Pipeline describes how to decompose a compound request and delegate its parts. Direct runners can bypass the router.

A family template is a directed stage graph
\begin{equation}
  \Pi_{\tau}=\langle N_{\tau},E_{\tau},D_{\tau}\rangle,
  \qquad
  n=\langle S_n,I_n,O_n,T_n,G_n,Q_n\rangle.
  \label{eq:pipeline}
\end{equation}
$N_{\tau}$ lists the stages, $E_{\tau}$ their artifact dependencies, and $D_{\tau}$ the budget and orchestration policy. At stage $n$, $S_n$ identifies relevant Skills, $I_n$ and $O_n$ specify inputs and outputs, $T_n$ limits tool access, $G_n$ sets checkpoints or review gates, and $Q_n$ defines success criteria.

We express the context relevant to stage $n_t$ as the union of four sets
\begin{equation}
  \mathcal{S}^{(t)}=
  \mathcal{S}_{\mathrm{persistent}}
  \cup\mathcal{S}_{\mathrm{pipeline}}(\tau)
  \cup\mathcal{S}_{\mathrm{stage}}(n_t)
  \cup\mathcal{S}_{\mathrm{tool}}(T_{n_t}).
  \label{eq:progressive-loading}
\end{equation}
Persistent context covers project rules and preferences. Pipeline and stage instructions describe the workflow and the current task. Tool contracts specify arguments and outputs. The service can load instructions by stage. The direct runner combines fixed files with task-specific matches and records what it loaded.

\begin{algorithm}[H]
\caption{Skill-to-Workflow Planning}
\label{alg:skill-workflow}
\small
\begin{algorithmic}[1]
\Require request $u$, project $X_0$, preferences $\mathcal{U}$, tool registry $\mathcal{T}$
\Ensure Pipeline $\Pi_q$, proposal $P_v$, contract $E_v$, and checks $\mathcal{V}_v$, or a revision request
\State Select $\tau\gets R(u,X_0,\mathcal{U})$ and load the persistent rules and Pipeline director
\State Instantiate $\Pi_q$ from the manifest for $\tau$ and initialize $C_v$ from the request and project
\For{each planning stage $n$ whose dependencies are ready}
  \State Load the stage Skills and tool contracts for $T_n$
  \State Prepare the required artifacts and update the constraint ledger $C_v$
  \State Check artifact structure, dependencies, feasibility, and budget
  \If{a required check fails or a material conflict remains unresolved}
    \State \Return a request for revision identifying the unmet requirement
  \EndIf
\EndFor
\State Derive $P_v$, $E_v$, and $\mathcal{V}_v$ from $\Pi_q$ and $C_v$
\State \Return $(\Pi_q,P_v,E_v,\mathcal{V}_v)$
\end{algorithmic}
\end{algorithm}

\Cref{alg:skill-workflow} describes the planning protocol. Skills and manifests specify requirements. Validators and runners enforce a subset of them. For example, a manifest can require a storyboard, but the runner still needs to check that it contains usable prompts. A declaration alone does not enforce that condition.

\subsection{Constraint Ledger and Contract Materialization}
\label{sec:constraint-propagation}

A constraint can appear in several records. We link these occurrences in a logical ledger with entries
\begin{equation}
  c_i=\langle k_i,v_i,o_i,\sigma_i,m_i,\phi_i\rangle.
  \label{eq:constraint-record}
\end{equation}
The key $k_i$ and value $v_i$ identify the constraint, $o_i$ its source, and $\sigma_i$ its scope. The mode $m_i$ distinguishes fixed, reviewable and derived fields. The check $\phi_i$ specifies the required evidence. In \cref{fig:method-overview}, the 15-second target applies to the whole film. Logo visibility applies separately to every shot.

When preparing a proposal, we use the following order of precedence to resolve conflicting instructions.
\begin{equation}
\begin{aligned}
  \text{system, safety, feasibility}
  &\succ \text{current request}
  \succ \text{source and project preservation}\\
  &\succ \text{reviewed proposal}
  \succ \text{active preference}
  \succ \text{Skill default}.
\end{aligned}
  \label{eq:precedence}
\end{equation}
For example, the current brief can override a saved preference for voiceover. After approval, any instruction that changes a material field requires a new review. The approved version remains unchanged.

Every stage that uses a fixed constraint must retain enough evidence to check it.
\begin{equation}
  \forall c_i\in C_v^{\mathrm{fixed}},\ \forall n_t\in\operatorname{Consumers}(c_i):
  \operatorname{Check}(c_i,X_t)=1.
  \label{eq:preservation}
\end{equation}
A logo can remain visible even when part of the product falls outside the frame. Logo visibility and product framing therefore require separate checks on the footage (Appendix~\ref{app:pilot}).

We summarize the records for a proposed revision $v$ as
\begin{equation}
  E_v=\langle id,v,\Pi_q,\mathcal{F}_v,\mathcal{A}_v,
  \Theta_v,C_v,\mathcal{V}_v,\mathcal{B}_v\rangle,
  \label{eq:execution-contract}
\end{equation}
where $\mathcal{F}_v$ identifies the Skills, $\mathcal{A}_v$ the assets, $\Theta_v$ the call arguments, and $\mathcal{B}_v$ the budget, output and fallback policies. The direct runner stores the exact text in \path{expanded_generation_prompt}. It hashes each prompt and shot contract separately, then hashes the ordered shot identifiers and digest pairs. The plan, review and delivery records jointly describe $C_v$. The service identifies a plan revision by a digest of its review document. This identifier is distinct from the schema version that tells a reader how to parse the file.

\Needspace{8\baselineskip}
\subsection{Planning Outputs}
\label{sec:planning-outputs}

Planning ends with three outputs, and each has one reader. The proposal is what the reviewer sees, so the review package should expose shot order, asset choices, exact prompts, timing, and expected costs. In the proposed ad, for example, a reviewer can check that each shot names the leaf logo. The contract is what the runner may send, and after approval the runner can detect an edited prompt by recomputing its digest. The verification plan is what the delivered film is checked against, and it addresses a different question, namely whether the logo is in fact visible in the finished ad. Planning itself has no media side effects: text and previews of existing assets are planning artifacts, whereas a generated preview is already a media action and must pass its own review gate.

\Needspace{10\baselineskip}
\section{Approval-Bound Execution}
\label{sec:approval-execution}

Approval covers a specific proposal and a specific set of actions, and execution must stay within both. This section gives the rules in the order of a run: revising and approving a plan (\cref{sec:versioned-approval}), checking each request against the approved contract (\cref{sec:action-guard}), recovering from an interruption (\cref{sec:checkpoint-recovery}), verifying the output (\cref{sec:verification}), and committing an editable project (\cref{sec:editable-commit}). The checks available at each step vary by interface, and we note where an interface implements only part of a rule.

\subsection{Versioned Proposal State Machine}
\label{sec:versioned-approval}

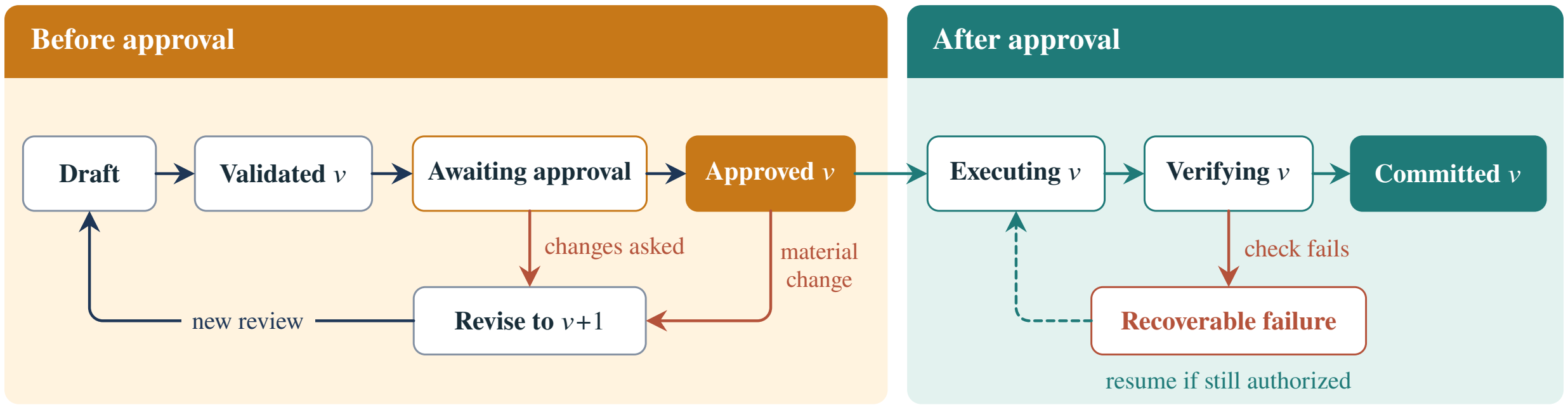
\begin{figure}[H]
\centering
\resizebox{0.98\linewidth}{!}{
\begin{tikzpicture}[uvFig,
 phase/.style={uCell,fill=white,draw=tNavy!55,line width=.6pt,rounded corners=1.3mm,minimum height=8.4mm,minimum width=20mm,font=\uBold{8.4}},
 waitstate/.style={phase,draw=tAmber,fill=white},
 runtime/.style={phase,draw=tTeal,fill=white},
 returnstate/.style={phase,minimum height=7.6mm,minimum width=26.2mm}]
\path[use as bounding box] (0,-1) rectangle (176,44);
\uvCard{0}{-1}{99.7}{44}{tAmber}{tAmberL}{8.2}
\uvCard{101.9}{-1}{176}{44}{tTeal}{tTealL}{8.2}
\node[uLeft,font=\uBold{9.6},text=white] at (3,39.9){Before approval};
\node[uLeft,font=\uBold{9.6},text=white] at (104.8,39.9){After approval};
\node[phase,minimum width=15mm] (draft) at (9.6,25){Draft};
\node[phase,minimum width=20mm] (valid) at (31.5,25){Validated $v$};
\node[waitstate,minimum width=26.4mm] (await) at (59.3,25){Awaiting approval};
\node[waitstate,minimum width=19mm,fill=tAmber,text=white] (approved) at (86.5,25){Approved $v$};
\node[runtime] (execute) at (114.2,25){Executing $v$};
\node[runtime,minimum width=19mm] (verify) at (138.2,25){Verifying $v$};
\node[runtime,minimum width=22mm,fill=tTeal,text=white] (commit) at (163,25){Committed $v$};
\foreach \p/\q in {draft/valid,valid/await,await/approved}{\draw[tFlow,line width=.9pt] (\p.east)--(\q.west);}
\foreach \p/\q in {approved/execute,execute/verify,verify/commit}{\draw[tFlow,line width=.9pt,draw=tTeal] (\p.east)--(\q.west);}
\node[returnstate] (revise) at (59.3,8.4){Revise to $v{+}1$};
\node[returnstate,draw=tRed,minimum width=31mm,text=tRed] (failure) at (138.2,8.4){Recoverable failure};
\draw[tFlow,line width=.9pt,draw=tRed] (await.south)--(revise.north);
\draw[tFlow,line width=.9pt,draw=tRed,rounded corners=1.5mm] (approved.south)|-(revise.east);
\draw[tFlow,line width=.9pt,rounded corners=1.5mm] (revise.west)-|(draft.south);
\draw[tFlow,line width=.9pt,draw=tRed] (verify.south)--(failure.north);
\draw[tFlow,line width=.9pt,draw=tTeal,dash pattern=on 2.25pt off 1.75pt,rounded corners=1.5mm] (failure.west)-|(execute.south);
\node[font=\uBody{7.9},text=tNavy,fill=tAmberL,inner xsep=1.2mm] at (27.5,8.4){new review};
\node[font=\uBody{7.9},text=tRed,anchor=west] at (61,16.6){changes asked};
\node[font=\uBody{7.6},text=tRed,anchor=west] at (87.6,14.4){material\\change};
\node[font=\uBody{7.9},text=tTeal] at (138.2,1.7){resume if still authorized};
\node[font=\uBody{7.9},text=tRed,anchor=west] at (140,16.6){check fails};
\end{tikzpicture}%
\unskip}
\caption{\textbf{Approval and revision in the execution protocol.} Gray arrows lead to review and teal arrows to execution. Red arrows mark revision or failure. The dashed return requires valid approval for the same actions.}
\label{fig:approval-state}
\end{figure}

In \cref{fig:approval-state}, a draft is validated and presented for review. A reviewer can approve it, ask for changes, or stop the workflow. The approval record $\alpha_v$ should identify the run, version, digest, decision, time, and scope. When the host supplies a reviewer identity, the record should retain it.

Let $\Delta_m(P_v,P_{v+1})$ be the set of changes to material fields. If this set is nonempty, the previous approval cannot authorize the revised proposal. The new version must pass validation and return to review.
\begin{equation}
  \Delta_m(P_v,P_{v+1})\neq\varnothing
  \Longrightarrow
  \operatorname{Valid}(\alpha_v,P_{v+1})=0
  \ \land\
  \operatorname{ReviewRequired}(P_{v+1})=1.
  \label{eq:approval-invalidation}
\end{equation}
The host passes the reviewed plan to direct runners with \texttt{-{}-approved-plan}. The service can verify ownership and a continuation token before claiming a paused stage atomically. Resuming a stage still leaves each tool request to be checked against the approved plan.

\subsection{Contract Binding and the Action Guard}
\label{sec:action-guard}

Let $\operatorname{Valid}(\alpha_v,P)$ indicate that the approval covers proposal $P$ and the action under consideration. For an action $a_t$, let $B_t(E_v)$ select the material fields authorized for its stage and let $C(a_t)$ select the corresponding fields from the concrete request. A canonical serializer removes differences in representation, such as key order. The approved action digest is
\begin{equation}
  d_{v,t}=H\!\left(\operatorname{Canon}(B_t(E_v))\right).
  \label{eq:action-digest}
\end{equation}
The protocol permits an action only if
\begin{align}
  \operatorname{Permit}(a_t\mid E_v,X_{t-1})=\mathbf{1}\big[\;&
  \operatorname{Valid}(\alpha_v,P_v)=1
  \land H(\operatorname{Canon}(C(a_t)))=d_{v,t} \notag\\
  &\land f_t\in\operatorname{AllowedTools}(n_t,E_v)
  \land \operatorname{Pre}(a_t,X_{t-1})\big].
  \label{eq:action-guard}
\end{align}
$X_{t-1}$ is the pre-call state. A failed check blocks the action pending revision or recovery.

A provider may require a different representation of the approved arguments. We write this conversion as
\begin{equation}
  \theta^{\mathrm{provider}}_t=L_{f_t}(B_t(E_v),\eta_t),
  \label{eq:lowering}
\end{equation}
where $\eta_t$ may supply a request identifier, a path, or a provider-specific encoding. $L_{f_t}$ must preserve the approved prompts, references, timing, captions, and fallback choices. An adapter may map an approved title and its display interval to Remotion properties. Rewriting the title requires review.

The direct generation runner implements a subset of \cref{eq:action-guard}. It rebuilds the shot contracts and expanded prompts, serializes the structured fields with a stable key order, and checks the stored SHA-256 digests. This detects inconsistent edits to a frozen plan, although a digest stored alongside the plan cannot establish who approved it. The edit runner checks the selected tool against an allowlist and uses the parameters from the approved proposal, without the same shot-level digest checks. In both runners the final call can still differ from the checked fields. A shot with no reference path can inherit a command-line image, changing the selected tool. Audio options can also change at execution. The Remotion handoff accepts title and brand overrides. A complete check would compare the approved values with the final arguments after the runner applies defaults and overrides.

\subsection{Checkpointed Execution and Duplicate Protection}
\label{sec:checkpoint-recovery}

Long-running provider tasks create an ambiguity that ordinary function retries do not capture. A timeout can mean that submission failed, or that a paid task is still running and its response was lost. The checkpoint after stage $n_t$ is
\begin{equation}
  K_t=\langle r,v,n_t,s_t,I_t,O_t,j_t,b_t,h_t\rangle.
  \label{eq:checkpoint}
\end{equation}
Here $r$ identifies the run and $s_t$ records the stage status. The sets $I_t$ and $O_t$ link input and output artifacts. The other fields are the job ID $j_t$ (if available), cost $b_t$, and contract digest $h_t$. The idempotency key
\begin{equation}
  \kappa_t=H\!\left(r\Vert v\Vert n_t\Vert \ell_t\Vert f_t\Vert
  \operatorname{Canon}(C(a_t))\right)
  \label{eq:idempotency}
\end{equation}
identifies repeated attempts at the same logical action. The identifier $\ell_t$ distinguishes separate shots that happen to use identical arguments. Each attempt receives a separate receipt, even if it reuses the key.

Suppose shot 2 of the ad in \cref{fig:method-overview} times out. If shots 1 and 3 are already valid and shot 2 has a provider identifier, the recovery policy calls for querying that job and reusing the other clips. An unknown job status leaves the operation unresolved (\cref{tab:failure-semantics}). This example describes a policy, and the interfaces implement it to different degrees. The direct runner processes shots in order and saves plans, digests, results and reports. It does not automatically resume individual shots. The service persists stage state and appends receipts for individual attempts. Some providers return job identifiers. Local records alone cannot guarantee remote deduplication under \cref{eq:checkpoint,eq:idempotency}.

\begin{table}[!ht]
\centering
\caption{Recovery rules and required evidence for costly actions or changes to a project.}
\label{tab:failure-semantics}
\scriptsize
\setlength{\tabcolsep}{4pt}
\renewcommand{\arraystretch}{1.08}
\begin{tabularx}{\linewidth}{@{\hspace{3pt}}P{3.15cm}P{4.25cm}P{4.35cm}L@{\hspace{3pt}}}
\toprule
\thd{Observed failure} & \thd{Required response} & \thd{Forbidden response} & \thd{Evidence} \\
\midrule
Timeout after provider assigns a task~ID & Resume polling the same task & Resubmit the paid task at once & Checkpoint and provider ID \\
Missing or corrupt output & Log failure and apply retry~policy & Report delivery from a path string & Media verification report \\
Approved prompt edited & Require fresh approval & Reuse approval for revised text & New proposal and review version \\
Runtime restarts & Restore contract, stage, and completed outputs & Lose approval or repeat completed~stages & Durable checkpoint \\
Renderer is unavailable & Use an approved fallback or stop & Select an unreviewed fallback & Render and fallback record \\
\bottomrule
\end{tabularx}
\end{table}

\Needspace{16\baselineskip}
\subsection{Multi-Level Verification}
\label{sec:verification}

For editable video delivery, the following four checks apply.
\begin{equation}
  V_Y(Y\mid E_v,X_T)=V_{\mathrm{file}}\land V_{\mathrm{media}}
  \land V_{\mathrm{task}}\land V_{\mathrm{project}}.
  \label{eq:verification}
\end{equation}
$V_{\mathrm{file}}$ checks existence, non-zero size, and container decodability. $V_{\mathrm{media}}$ probes codec, duration, aspect ratio, frame rate, audio streams, and corruption. $V_{\mathrm{task}}$ checks the approved assets, captions, logo and preservation constraints, shot count, requested transformation, or understanding output. $V_{\mathrm{project}}$ checks artifact links, asset registration, timeline consistency, and provenance back to version $v$. For a file-only request, the project check is vacuous. The separate process check $V_P$ still requires a valid trace.

The direct runner records probe information and the status returned by the tool. A successful tool response alone cannot establish all four conditions in \cref{eq:verification}. For example, the final file may decode at the requested aspect ratio even though the logo disappeared during a transition. Verifying that requirement calls for inspecting the rendered content. Verifying editability requires opening the project.

\subsection{Editable Project Commit}
\label{sec:editable-commit}

For a task that requires editable delivery, we define a project commit as
\begin{equation}
  \operatorname{Commit}_v=
  \langle A^{\mathrm{new}},\Delta L,Z^{\mathrm{new}},Y,\mathrm{report}\rangle,
  \label{eq:project-commit}
\end{equation}
where $A^{\mathrm{new}}$ contains registered media, $\Delta L$ is the timeline or project update, $Z^{\mathrm{new}}$ links the plan, approval, tool trace, intermediates, and verification evidence, $Y$ is the rendered deliverable, and $\mathrm{report}$ records timing, failures, and deviations. The commit links each delivered asset to the approved request.

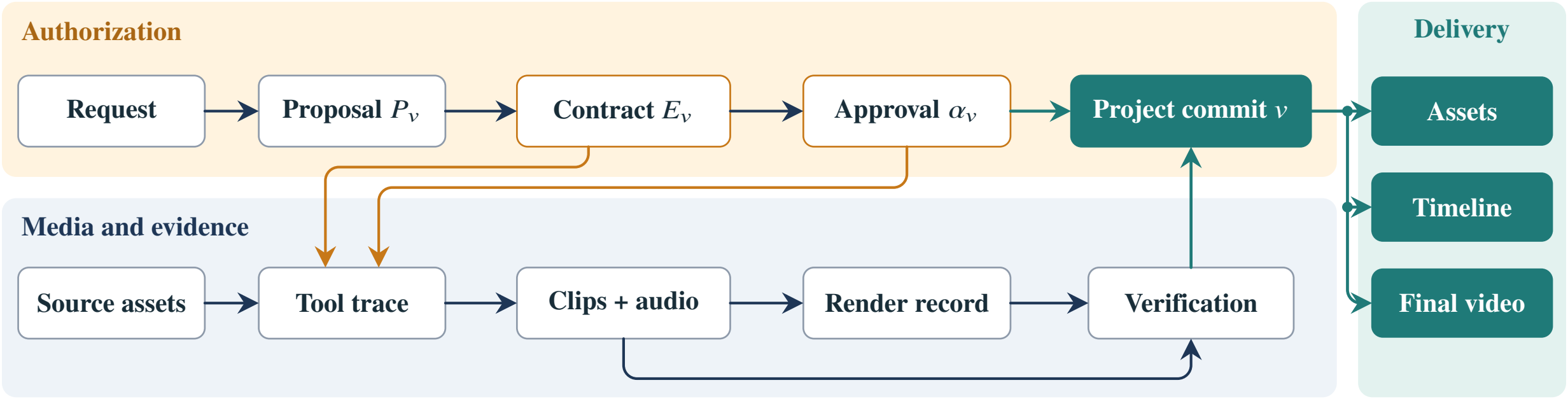
\begin{figure}[H]
\centering
\resizebox{0.98\linewidth}{!}{
\begin{tikzpicture}[uvFig,
 record/.style={uCell,fill=white,draw=tNavy!50,line width=.55pt,rounded corners=1.2mm,minimum height=8.0mm,minimum width=21.85mm,font=\uBold{8.5}},
 media/.style={record},
 verified/.style={record,draw=tTeal,text=tTeal},
 resultnode/.style={record,draw=tTeal,fill=tTeal,text=white,minimum height=7.6mm,minimum width=20.25mm},
 edgeP/.style={tFlow,line width=.85pt,rounded corners=1.51mm},edgeV/.style={tFlow,line width=.95pt,draw=tTeal,rounded corners=1.51mm}]
\path[use as bounding box] (0,-3) rectangle (176,41.5);
\fill[tAmberL,rounded corners=1.6mm] (0,21.8) rectangle (150.2,41.5);
\fill[tPanel,rounded corners=1.6mm] (0,-3) rectangle (150.2,19.4);
\fill[tTealL,rounded corners=1.6mm] (152.6,-3) rectangle (176,41.5);
\node[uLeft,font=\uBold{8.6},text=tAmber!85!black] at (2.2,38.2){Authorization};
\node[uLeft,font=\uBold{8.6},text=tNavy] at (2.2,16.2){Media and evidence};
\node[font=\uBold{8.6},text=tTeal] at (164.3,38.2){Delivery};
\node[record,minimum width=21mm] (request) at (12.33,29.2){Request};
\node[record,minimum width=21mm] (plan) at (39.4,29.2){Proposal $P_v$};
\node[record,draw=tAmber,minimum width=24mm] (review) at (69.95,29.2){Contract $E_v$};
\node[record,draw=tAmber,minimum width=23.31mm] (contract) at (101.83,29.2){Approval $\alpha_v$};
\node[record,draw=tTeal,fill=tTeal,text=white,minimum width=27mm] (commit) at (133.8,29.2){Project commit $v$};
\node[media,minimum width=21mm] (sources) at (12.33,7.6){Source assets};
\node[record,minimum width=21mm] (calls) at (39.4,7.6){Tool trace};
\node[media,minimum width=24mm] (clips) at (69.95,7.6){Clips + audio};
\node[record,minimum width=23.31mm] (render) at (101.83,7.6){Render record};
\node[record,minimum width=23.1mm] (verify) at (133.8,7.6){Verification};
\node[resultnode] (assets) at (164.3,29.2){Assets};
\node[resultnode] (timeline) at (164.3,18.4){Timeline};
\node[resultnode] (video) at (164.3,7.6){Final video};
\foreach \p/\q in {request/plan,plan/review,review/contract,sources/calls,calls/clips,clips/render,render/verify}{\draw[edgeP] (\p.east)--(\q.west);}
\draw[edgeP,draw=tAmber] (66,25.2)--(66,22.9)--(36.4,22.9)--(36.4,11.6);
\draw[edgeP,draw=tAmber] (101.83,25.2)--(101.83,20.6)--(42.4,20.6)--(42.4,11.6);
\draw[edgeP] (clips.south)--(69.95,-.9)--(133.8,-.9)--(133.8,3.6);
\draw[edgeV] (verify.north)--(commit.south);
\draw[edgeV] (contract.east)--(commit.west);
\draw[edgeV] (commit.east)--(assets.west);
\draw[edgeV] (151.4,29.2)--(151.4,7.6)--(video.west);
\draw[edgeV] (151.4,18.4)--(timeline.west);
\foreach \yy in {29.2,18.4}{\fill[tTeal] (151.4,\yy) circle (.6);}
\end{tikzpicture}%
\unskip}
\caption{\textbf{Records required for editable delivery.} Gray arrows connect inputs, authorization and tool outputs to their checks. Teal arrows link the approval and verification results to a project update and its deliverables.}
\label{fig:project-commit}
\end{figure}

Remotion supports titles, captions, overlays, and brand elements. FFmpeg supports merging, audio processing and subtitle rendering in Advanced SubStation Alpha (ASS) format. Because a fallback can change typography or timing, its use should be part of the reviewed contract. In the Web workbench, media can be registered as assets and placed on the timeline. A direct run can retain local clips, edit decisions, and a report without creating that timeline. \Cref{fig:project-commit} specifies the links needed to treat the result as an editable project.

\section{Experiments}
\label{sec:experiment}

The experiments test the two claims of the introduction on real productions, and each claim becomes one research question. \textbf{RQ1} asks whether planning with Skills carries more of a brief into the film than sending the brief directly, which tests the craft gap. \textbf{RQ2} asks whether the records of an approval-bound run let a creator locate the step at which a direction was lost, which tests the governance gap. \Cref{sec:setup} describes the cases, the two conditions, and the measures, and \cref{sec:rq1,sec:rq2} answer the two questions in turn.

\subsection{Experimental Setup}
\label{sec:setup}

\noindent\textbf{Cases and conditions.} Each brief defines one case, regardless of its shot count. The two main cases are \emph{Cyber Hunt}, a 30\,s multi-shot action short, and \emph{Neon Alley}, a 10\,s one-take with a choreographed camera. Every case yields two films. \emph{Direct} sends the original brief verbatim to the video model. \SysName sends the expanded request from the archived showcase run, which matches the reviewed prompts, durations, and aspect ratios of that run. Both films of a pair come from one text-only call to Seedance~2.5 (\texttt{doubao-seedance-2-5-260628}) at $1280\times720$ and 24 frames per second, with native audio and the same target duration. The seeds of the showcase runs are unknown, so the pairs are not seed-matched. A third brief, \emph{Midnight Interrogation}, is excluded from scoring because its direct control returned no video. A pilot with two five-second briefs on Seedance~2.0, where both conditions share a seed, is in Appendix~\ref{app:pilot}.

\noindent\textbf{Brief criteria for RQ1.} For each brief we wrote eight binary criteria after the showcase film existed and before we generated its control, and \cref{fig:cyber-hunt,fig:neon-alley} list them. An AI reviewer examined the films with the condition labels hidden, including the sound of \emph{Neon Alley}, and we checked ambiguous events against the original frames. A criterion scores one when the evidence is observable and zero when it is missing or unclear, so coverage is the number of criteria met out of eight. Criteria can overlap. In \emph{Neon Alley}, for example, a continuous crossing into the bar presupposes that the camera enters it, so one missed movement can cost two points.

\noindent\textbf{Trace measures for RQ2.} A planned run leaves three records of every direction: the reviewed storyboard, the submitted request, and the film. For RQ2 we compare them on \emph{Cyber Hunt}, whose request specifies six timed passages. We match each new view, in story order, to its zero-based first frame $f_i$ and report the signed offset $f_i-24t_i$ from the planned start $t_i$ in frames, and we look for cuts that neither the storyboard nor the request contains. \emph{Direct} has no plan and no schedule, so these measures apply to the planned film only, and none of them adds coverage points.

\subsection{RQ1: Does Planning with Skills Carry More of the Brief into the Film?}
\label{sec:rq1}\label{sec:chase}\label{sec:alley}

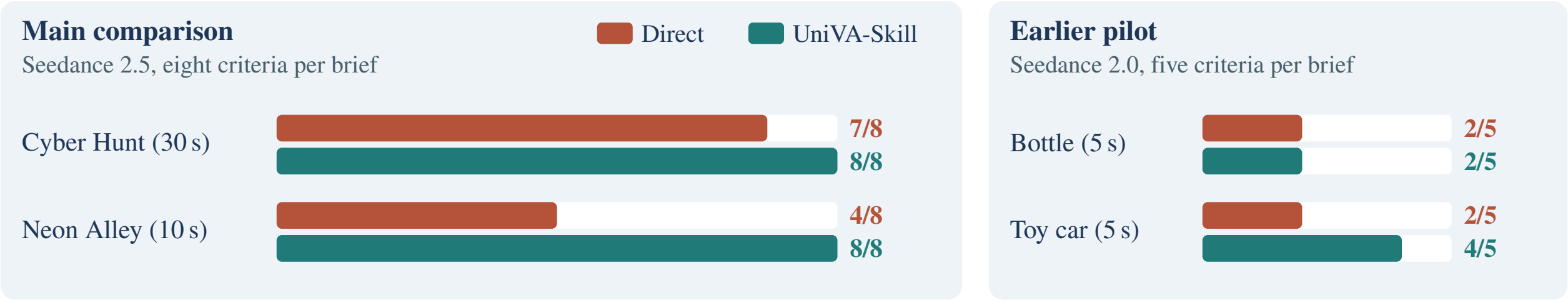
\begin{figure}[!htb]
\centering
\resizebox{\linewidth}{!}{
\begin{tikzpicture}[uvFig]
\path[use as bounding box] (0,0) rectangle (176,33.5);
\newcommand{\panel}[4]{
 \fill[tPanel,rounded corners=1.6mm] (#1,0) rectangle (#2,33.5);
 \node[uLeft,font=\uBold{9},text=tNavy] at (#1+2.4,29.9){#3};
 \node[uLeft,font=\uBody{7.8},text=uGray] at (#1+2.4,26.1){#4};}
\newcommand{\pair}[9]{%
 \node[uLeft,font=#9,text=tNavy] at (#1,#4){#5};
 \foreach \dy/\v/\col in {1.85/#6/condDirect,-1.85/#7/condSkill}{
  \fill[white,rounded corners=.6mm] (#2,#4+\dy-1.5) rectangle (#2+#3,#4+\dy+1.5);
  \fill[\col,rounded corners=.6mm] (#2,#4+\dy-1.5) rectangle ({#2+#3*\v/#8},#4+\dy+1.5);
  \node[uLeft,font=\uBold{8.2},text=\col] at (#2+#3+1.4,#4+\dy){\v/#8};}}
\panel{0}{108}{Main comparison}{Seedance 2.5, eight criteria per brief}
\pair{2.4}{31}{63}{17.4}{Cyber Hunt (30\,s)}{7}{8}{8}{\uBody{8.4}}
\pair{2.4}{31}{63}{7.6}{Neon Alley (10\,s)}{4}{8}{8}{\uBody{8.4}}
\panel{111}{176}{Earlier pilot}{Seedance 2.0, five criteria per brief}
\pair{113.4}{135}{28}{17.4}{Bottle (5\,s)}{2}{2}{5}{\uBody{8.4}}
\pair{113.4}{135}{28}{7.6}{Toy car (5\,s)}{2}{4}{5}{\uBody{8.4}}
\fill[condDirect,rounded corners=.5mm] (67,28.7) rectangle +(4,2.4);\node[uLeft,font=\uBody{8},text=tNavy] at (72,29.9){Direct};
\fill[condSkill,rounded corners=.5mm] (84,28.7) rectangle +(4,2.4);\node[uLeft,font=\uBody{8},text=tNavy] at (89,29.9){UniVA-Skill};
\end{tikzpicture}%
\unskip}
\caption{\textbf{Brief criteria met by each film.} Each bar is the share of a brief's binary criteria that the film meets, and the fraction gives the count. Over the two main briefs, the planned films meet 16 of 16 criteria and the direct films 11 of 16. The pilot on an older model is described in \cref{app:pilot}.}
\label{fig:coverage}
\end{figure}

\noindent\textbf{The planned films meet every criterion, and the direct films miss five of sixteen.} \Cref{fig:coverage} gives the coverage of each film. With \SysName both films meet 8 of 8 criteria, whereas \emph{Direct} meets 7 of 8 on \emph{Cyber Hunt} and 4 of 8 on \emph{Neon Alley}. The pilot on the older model points the same way with a smaller margin, 6 of 10 against 4 of 10. The five misses are not scattered across the briefs. Both conditions render the settings, characters, props, and sound that the briefs name, and every missed criterion concerns motion over time: who follows whom, and where the camera goes.

\begin{figure}[!t]
\centering
\resizebox{\linewidth}{!}{\input{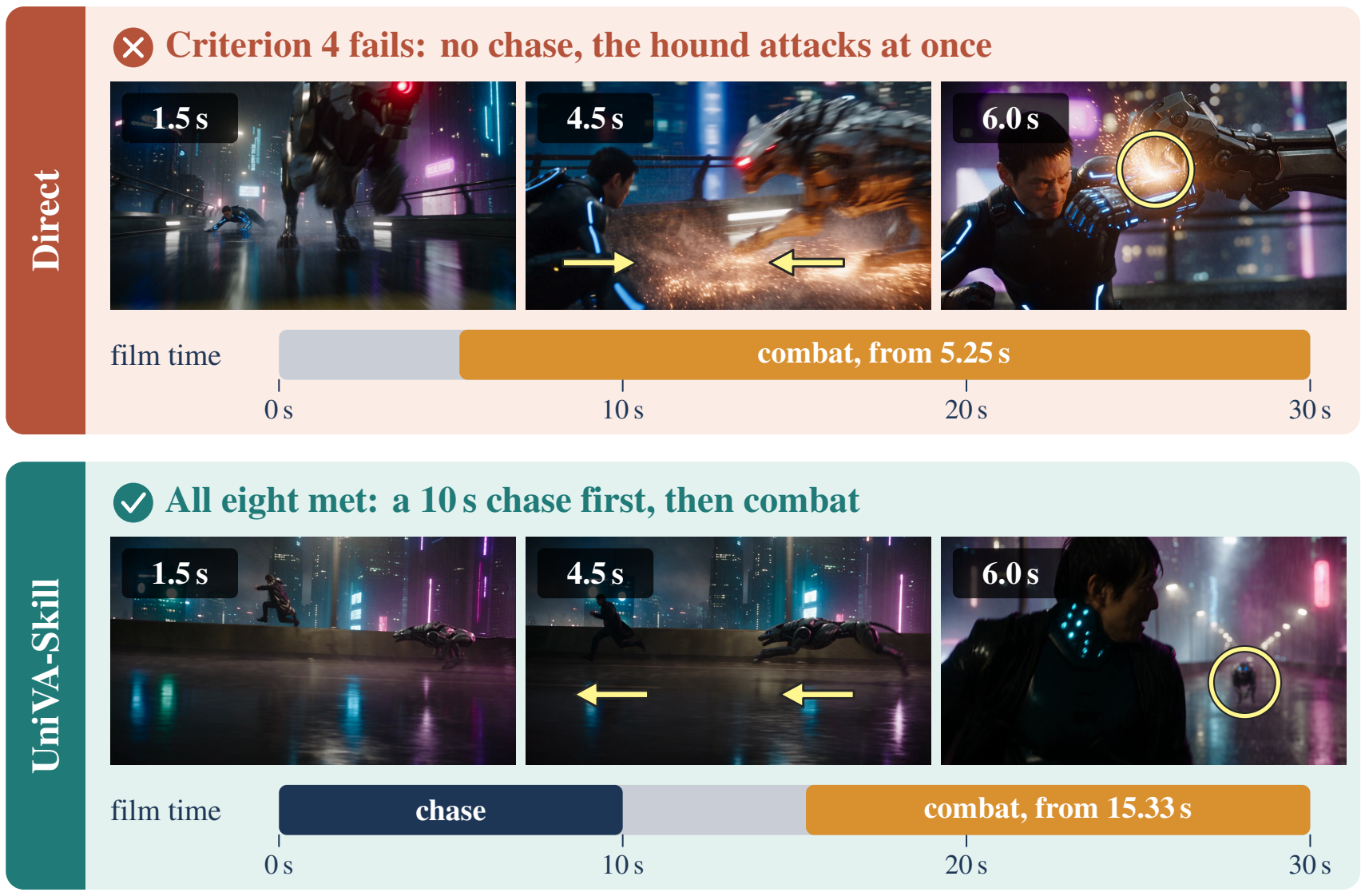}\unskip}
\caption{\textbf{Cyber Hunt: the direct film has no chase.} The card lists the brief and its eight binary criteria (\cref{sec:setup}), with the result for each film. Both films use the same video model, and frames are taken at the same playback times; arrows mark facing direction and circles the point of contact. The bar shows what each 30\,s film contains (grey: neither chase nor combat). \emph{Direct} goes to combat at 5.25\,s. With UniVA-Skill, the hound trails the runner for 10\,s and first contact comes at 15.33\,s.}
\label{fig:cyber-hunt}
\end{figure}

\begin{figure}[!t]
\centering
\resizebox{\linewidth}{!}{
\begin{tikzpicture}[uvFig]
\def\caseH{29.2}\def\caseTop{60.8}\def\caseStep{4.05}
\path[use as bounding box] (0,0) rectangle (176,\caseTop);
\caseCard{``A 10\,s one-take: rise from a rain-soaked neon\\alley into a noodle bar and orbit a courier\\sliding a sealed red envelope. No voiceover.''}
 {Rain-wet neon alley/1/1,Rise to an upper opening/1/1,{\uBold{7.7}Enter the noodle bar}/0/1,{\uBold{7.7}Continuous crossing}/0/1,{\uBold{7.7}Arc around the courier}/0/1,Sealed red envelope/1/1,{\uBold{7.7}Envelope slides on a surface}/0/1,Rain sound and no voiceover/1/1}{4}{8}
\caseRow{31.6}{condDirect}{tRoseL}{Direct}{0}{Criteria 3, 4, 5 and 7 fail: the camera stays outside}
\caseRow{0}{condSkill}{tTealL}{UniVA-Skill}{1}{All eight met: the camera enters and orbits the hand}
\newcommand{\panelwidth}{35.6mm}
\caseFrame{0}{31.6}{\alleyPanel{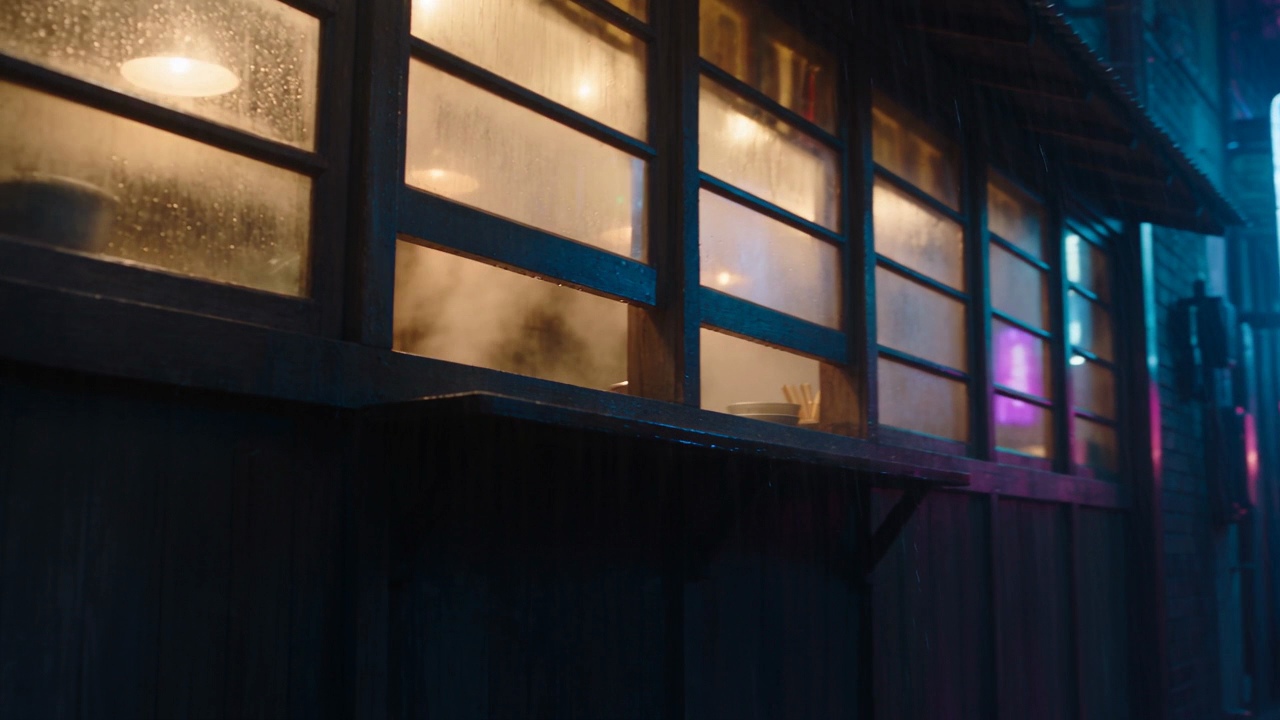}{48,158}{544,246}}{5.5\,s}
\caseFrame{1}{31.6}{\alleyPanel{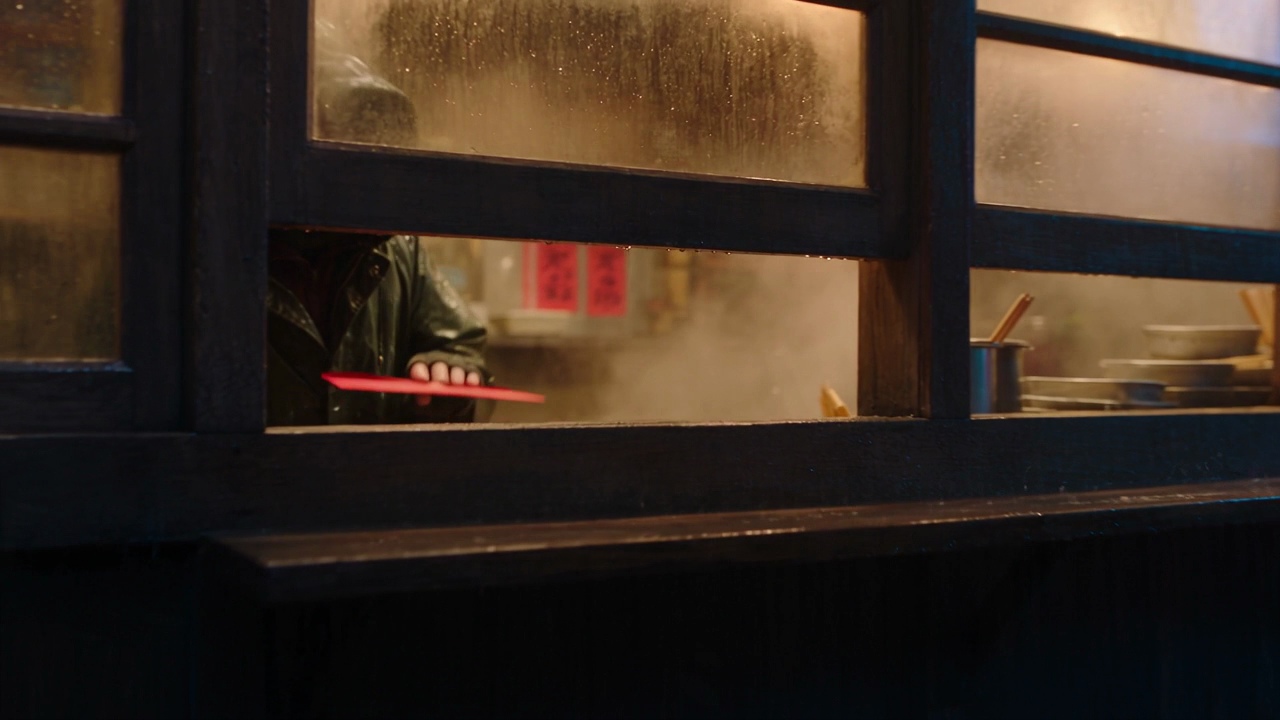}{38,219}{600,207}}{7.5\,s}
\caseFrame{2}{31.6}{\alleyPanel{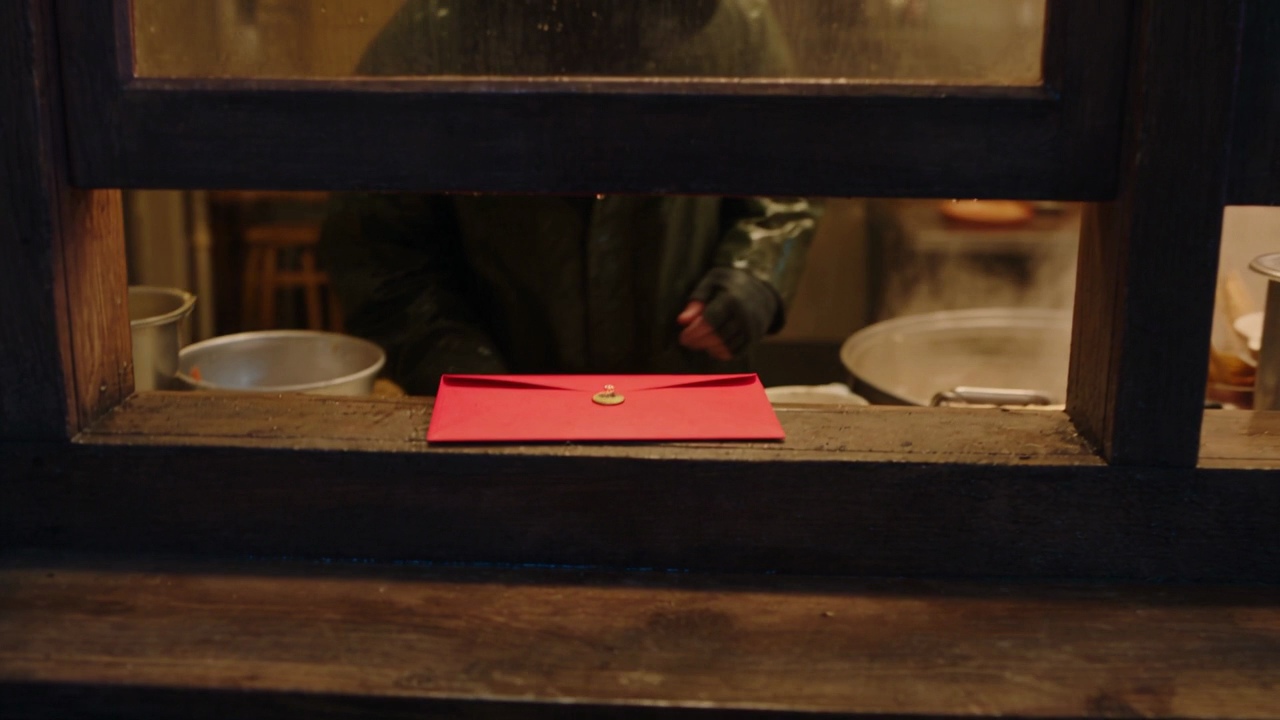}{39,223}{552,232}}{9.5\,s}
\caseFrame{0}{0}{\alleyPanel{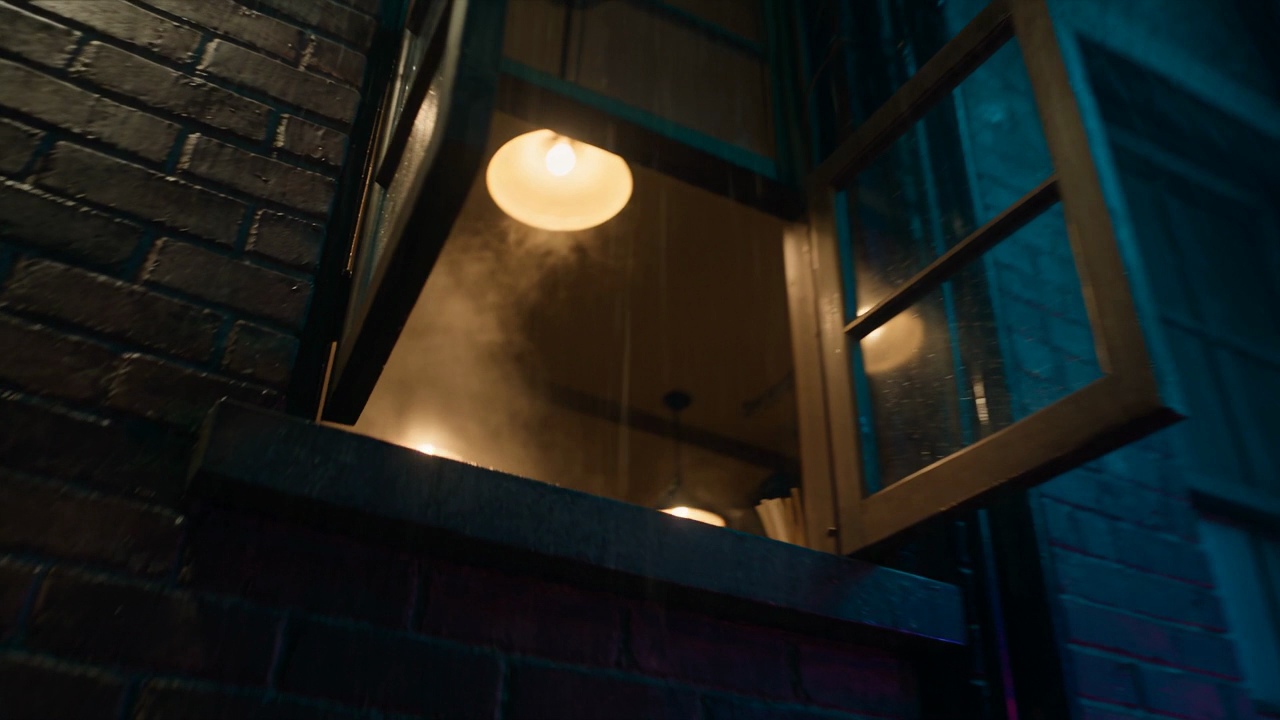}{118,205}{473,292}}{5.5\,s}
\caseFrame{1}{0}{\alleyPanel{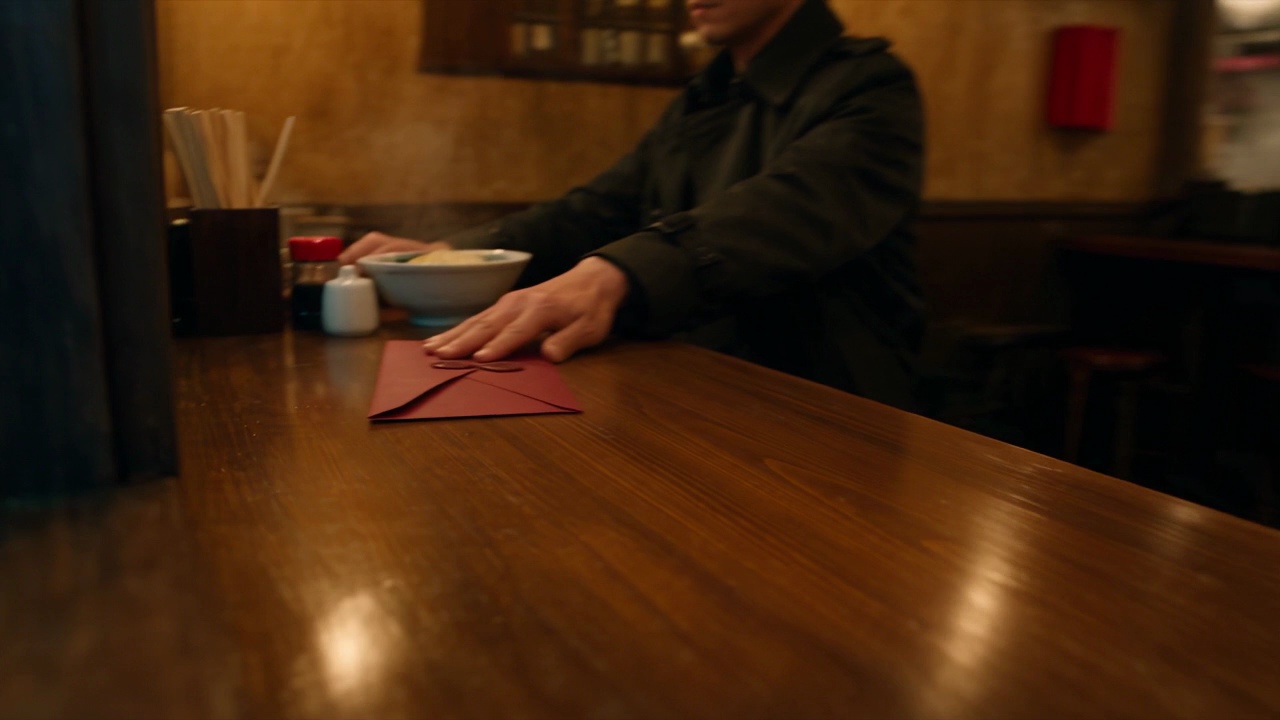}{78,9}{89,238}}{7.5\,s}
\caseFrame{2}{0}{\alleyPanel{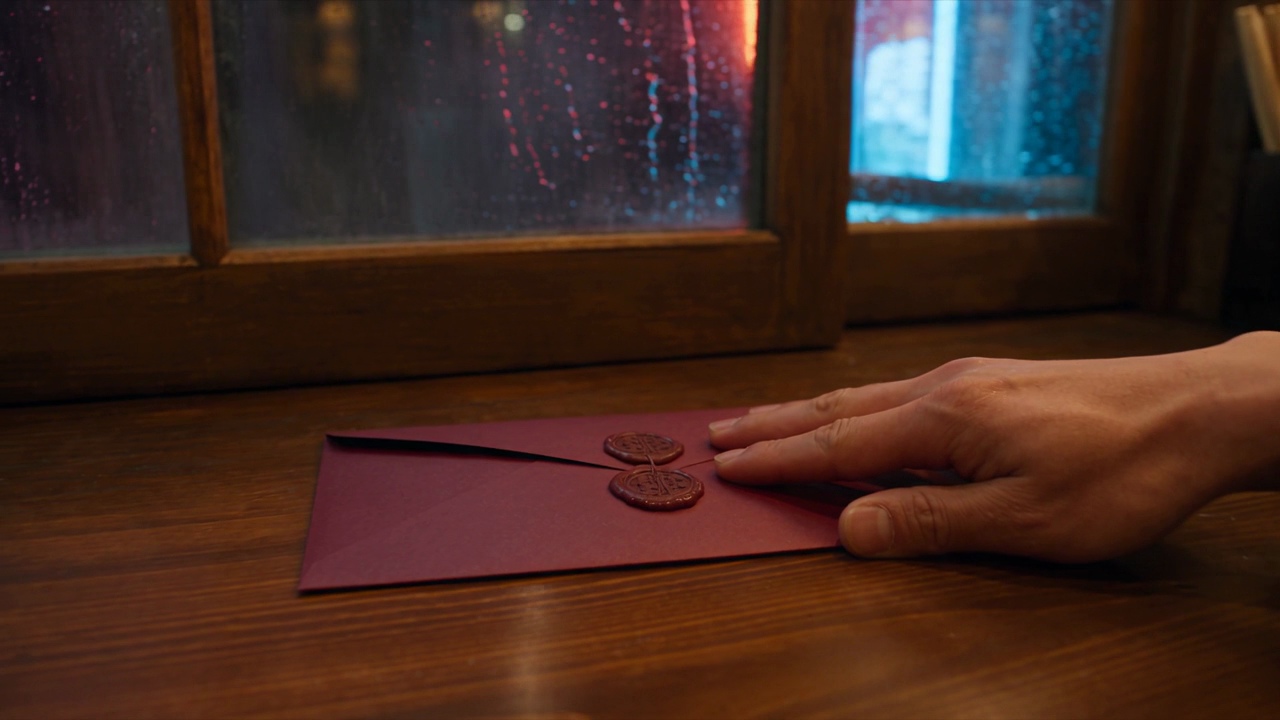}{12,200}{559,150}}{9.5\,s}
\end{tikzpicture}%
\unskip}
\caption{\textbf{Neon Alley: only the planned camera enters the bar.} The card lists the brief and its eight binary criteria, with the result for each film. Frames are taken at the same playback times, and yellow lines trace the window edges. In \emph{Direct}, the camera rises but stays outside, and the envelope lands on the sill. With UniVA-Skill, the camera crosses the sill and arcs around the hand as the envelope slides along the counter. Neither film shows a cut.}
\label{fig:neon-alley}
\end{figure}

\noindent\textbf{In Cyber Hunt, the missing criterion is the chase.} The brief asks for a high-speed chase and close combat on a rainy bridge (\cref{fig:cyber-hunt}). In \emph{Direct}, the hound runs past a sliding man and turns to fight, and the first flash at claw contact occurs at frame 126, or 5.25\,s. The storyboard of the planned run opens with five seconds of pursuit, and the approved prompt describes a runner ``pursued at full stride by the cyber-hound.'' In the planned film the hound trails the runner across the cut from a side view to a frontal view, and first contact comes at frame 368, or 15.33\,s, about ten seconds later (\cref{tab:paired-results}). The brief sets no preferred impact time, so contact time describes pacing and is not scored. What is scored is that a viewer of the planned film sees a chase before the fight, and a viewer of the direct film does not.

\noindent\textbf{In Neon Alley, the missing criteria are the camera's entry and orbit.} The brief asks the camera to rise from the alley to a second-floor noodle bar and to orbit a courier in one take (\cref{fig:neon-alley}). The plan makes this path explicit by adding an open window to cross and a $180^\circ$ turn around the courier. In \emph{Direct}, the camera rises but stays outside the window, and the envelope lands on the sill, so the film misses entry, continuous crossing, the arc, and the slide along a surface. The planned camera crosses the sill and arcs around the hand as the envelope slides along the counter, which completes all three steps of the camera path against one of three for \emph{Direct} (\cref{tab:paired-results}). Neither film shows a cut. Two caveats apply: the rise earns credit in \emph{Direct} although the exact floor is unclear, and the full $180^\circ$ of the planned turn cannot be verified from the frames.

\begin{table}[!htb]
\centering
\caption{Motion measures for the two main pairs. The camera path regroups three of the coverage criteria. Transition error is measured only where the request includes timed passages. Arrows give the preferred direction, and a dash means no schedule applies.}
\label{tab:paired-results}
\footnotesize
\setlength{\tabcolsep}{5pt}
\begin{tabularx}{.86\linewidth}{@{\hspace{3pt}}P{2.4cm}Lrr@{\hspace{3pt}}}
\toprule
\thd{Brief} & \thd{Measure} & \thd{Direct} & \thd{UniVA-Skill} \\
\midrule
Cyber Hunt & First flash at contact (descriptive) & 5.25\,s & 15.33\,s \\
Cyber Hunt & Mean absolute transition error $\downarrow$ & --- & 0.367\,s \\
Neon Alley & Camera path (rise, entry, arc) $\uparrow$ & 1/3 & \textbf{3/3} \\
Neon Alley & Visible cuts (one take requested) $\downarrow$ & 0 & 0 \\
\bottomrule
\end{tabularx}
\end{table}

\noindent\textbf{Answer to RQ1.} In both cases the planned film carries more of the brief into the footage, and the difference lies in the directions that a brief states in a few words and a film must stage over several seconds. This answer holds for two briefs with one control each. It shows that the effect exists and what kind of requirement it concerns, and it does not estimate how often or by how much planning helps.

\subsection{RQ2: Can the Records Locate Where a Direction Was Lost?}
\label{sec:rq2}\label{sec:timing}

A direction can be lost at three steps. It may never enter the storyboard, the submitted request may differ from the approved one, or the video model may not render what the request says. Because a planned run keeps all three records, a disagreement between two of them identifies the step. We apply this reading to the planned \emph{Cyber Hunt} film.

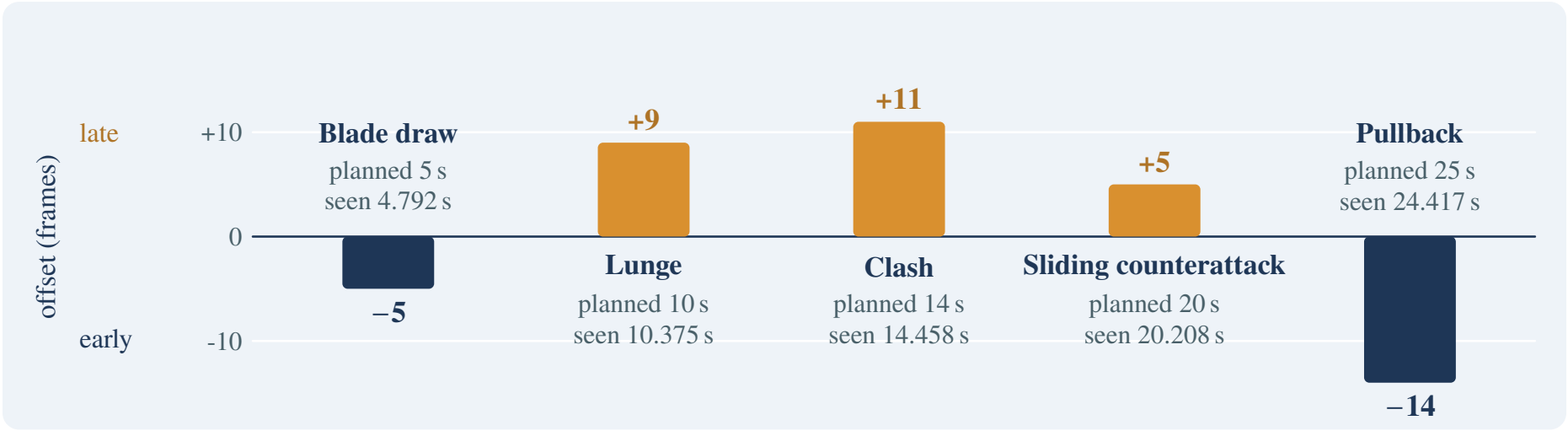
\begin{figure}[!htb]
\centering
\resizebox{.74\linewidth}{!}{
\begin{tikzpicture}[uvFig]
\path[use as bounding box] (0,6) rectangle (150,47);
\fill[tPanel,rounded corners=1.6mm] (0,6) rectangle (150,47);
\foreach \f in {-10,10}{\draw[white,line width=.6pt] (24,24.5+\f)--(147,24.5+\f);\node[font=\uBody{7.2},text=uGray,anchor=east] at (23,24.5+\f){\ifnum\f>0 +\fi\f};}
\draw[tNavy,line width=.6pt] (24,24.5)--(147,24.5);
\node[font=\uBody{7.2},text=uGray,anchor=east] at (23,24.5){0};
\node[font=\uBody{7.6},text=tNavy,rotate=90] at (4.4,24.5){offset (frames)};
\node[font=\uBody{7.4},text=caseFight!80!black,anchor=west] at (7.4,34.5){late};
\node[font=\uBody{7.4},text=tNavy,anchor=west] at (7.4,14.5){early};
\foreach \name/\tgt/\obs/\off [count=\i from 0] in {Blade draw/5/4.792/-5,Lunge/10/10.375/9,Clash/14/14.458/11,Sliding counterattack/20/20.208/5,Pullback/25/24.417/-14}{
 \pgfmathsetmacro{\x}{37+\i*24.5}
 \ifnum\off>0
  \fill[caseFight,rounded corners=.5mm] (\x-4.4,24.5) rectangle (\x+4.4,24.5+\off);
  \node[font=\uBold{8.2},text=caseFight!80!black] at (\x,24.5+\off+2.2){+\off};
  \node[font=\uBold{7.8},text=tNavy,align=center] at (\x,21.6){\name};
  \node[font=\uBody{7.2},text=uGray,align=center] at (\x,16.6){planned \tgt\,s\\seen \obs\,s};
 \else
  \fill[tNavy,rounded corners=.5mm] (\x-4.4,24.5+\off) rectangle (\x+4.4,24.5);
  \node[font=\uBold{8.2},text=tNavy] at (\x,24.5+\off-2.2){$-$\pgfmathparse{int(-\off)}\pgfmathresult};
  \node[font=\uBold{7.8},text=tNavy,align=center] at (\x,34.4){\name};
  \node[font=\uBody{7.2},text=uGray,align=center] at (\x,29.4){planned \tgt\,s\\seen \obs\,s};
 \fi}
\end{tikzpicture}%
\unskip}
\caption{\textbf{Planned and observed transitions in the UniVA-Skill film of Cyber Hunt.} Each bar is the offset of a new passage from its planned start, in frames (24 per second). Positive offsets are late. The opening and the extra cut within the lunge are excluded.}
\label{fig:timing}
\end{figure}

\noindent\textbf{The scheduled transitions arrive within 0.6\,s of the plan.} \Cref{fig:timing} compares the five scheduled passages after the opening with the first frame of each new view. The absolute offsets average 8.8 frames (0.367\,s) and peak at 14 frames (0.583\,s), and they fall on both sides of the schedule. For these passages the storyboard, the request, and the film agree to within about half a second, so nothing was lost between them.

\begin{figure}[!htb]
\centering
\resizebox{.68\linewidth}{!}{\input{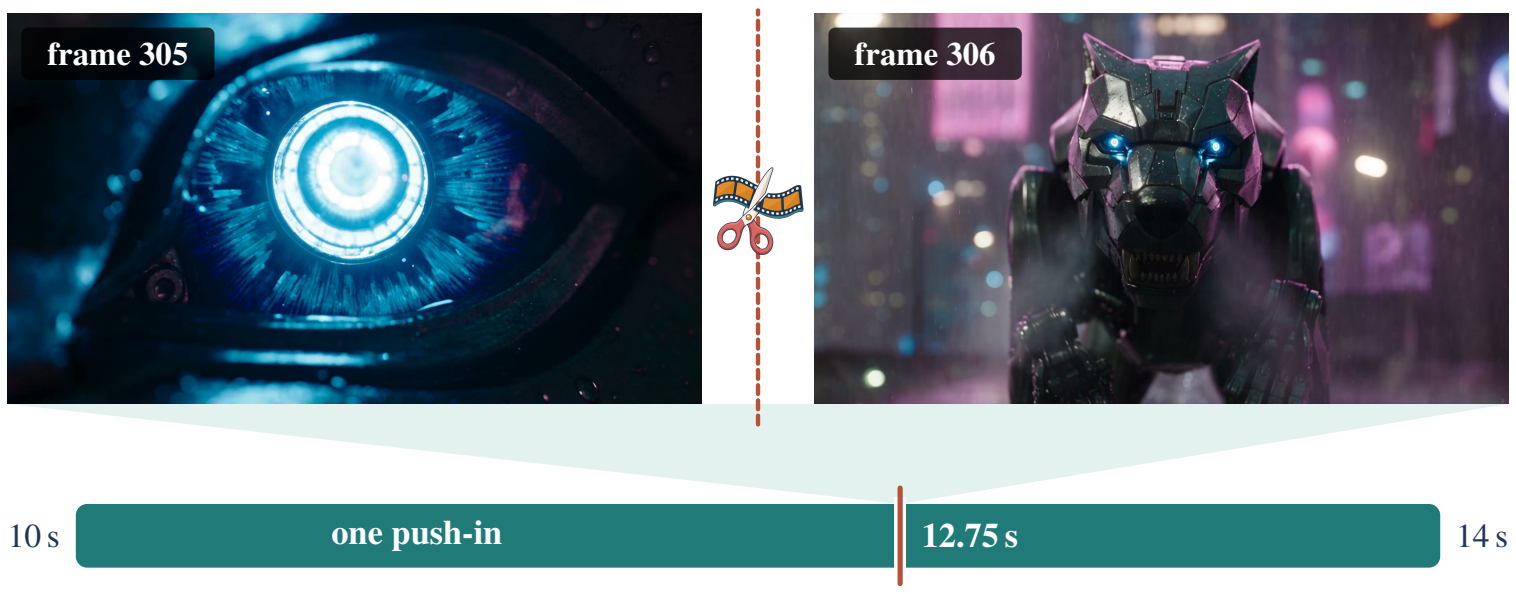}\unskip}
\caption{\textbf{An unscheduled cut in Cyber Hunt.} The plan and the request describe one push-in from 10 to 14\,s (bar). At 12.75\,s, two consecutive frames switch from the eye to a frontal view of the hound.}
\label{fig:extra-cut}
\end{figure}

\noindent\textbf{One cut appears in neither the storyboard nor the request.} At 12.75\,s the view switches from the hound's eye to a frontal view of its head (\cref{fig:extra-cut}). The storyboard and the submitted request both describe this interval, from 10 to 14\,s, as a single push-in on the eye. Since the two earlier records agree with each other and disagree with the film, the deviation arose in generation, not in planning or dispatch. The creator therefore knows what to do: the plan needs no change, and the passage around 12.75\,s can be regenerated or re-edited while the rest of the film is kept. The comparison locates the deviation, and it cannot explain why the model introduced it.

\noindent\textbf{Answer to RQ2.} For this film the records do locate a lost direction, down to the step and the second. The contrast with \emph{Direct} is instructive. Its missing chase cannot be traced at all, because no storyboard exists against which the film could be compared. The test covers one of the three steps. Our cases contain no mismatch between an approved and a submitted request, and they do not exercise recovery after a timeout.

\section{Discussion}
\label{sec:discussion}

\noindent\textbf{What the evidence supports.} The two questions have a positive answer in the cases we could run. Planned films met all sixteen brief criteria where direct films met eleven, and the records of a planned run located an unscheduled cut at the step that produced it. Both findings are existence results. They show that the two mechanisms work as designed on real productions, and that the requirements at stake concern motion over time. They do not establish a rate, an average gain, or a comparison with other agents.

\noindent\textbf{Why planning may change the film.} We offer an interpretation, which the present design cannot confirm. A brief names an outcome such as ``a chase'' or ``into a noodle bar'', and the video model must decide how to stage it. The planned requests state the staging: five seconds of pursuit before contact, an open window to cross, a turn around the courier. They are also far longer than the briefs, 11{,}937 characters against 116 for \emph{Cyber Hunt} and 7{,}967 against 245 for \emph{Neon Alley}. Skills thus appear to move staging decisions out of the video model and into a plan that a person can read. A long prompt written without Skills might achieve the same coverage, and our pairs cannot separate the contribution of the Skills from that of prompt length, nor that of approval from that of expansion. An ablation that holds prompt length fixed is needed to settle this point.

\noindent\textbf{What the records change for the creator.} The practical value of the trace is that it turns a bad film into a specific repair. A direction that is absent from the storyboard calls for a planning change. A request that differs from the approved one calls for a check before dispatch. When plan and request agree and the film deviates, as at 12.75\,s, only the affected passage needs to be regenerated. The same case also shows the limit of coverage as a measure: the planned \emph{Cyber Hunt} film meets all eight criteria and still contains a cut that the plan did not ask for. Coverage counts what a brief requires, and it is silent on defects that the brief never anticipated.

\noindent\textbf{What the harness costs.} These benefits are not free. A planned run adds a planning phase, a human review before each paid call, a much longer request, and a set of records to store. We did not measure planning time, review time, or spend, and each of our films used a single generation call, so we cannot state the overhead. We expect the trade to favor the harness when calls are paid and the result goes to a client, and to favor direct generation for quick drafts, where a miss costs little and the clip can simply be generated again.

\noindent\textbf{Protocol and implementation.} The report specifies more than the experiments exercise. The direct runner implements the freezing of shot contracts and the digest check before generation. It does not yet record who approved a plan, compare the final provider arguments after defaults and overrides, or resume single shots after a timeout. Recovery and duplicate protection (\cref{sec:checkpoint-recovery}) and the editable project commit (\cref{sec:editable-commit}) are therefore specified but untested here. Of the four requirements of commercial-grade work, our evidence addresses following the brief and, in part, accountability. Consistent craft across long productions and editability after delivery remain to be shown.

\noindent\textbf{Threats to validity.} Several choices limit what the cases can show. Each brief has one control and the showcase seeds are unknown, so chance differences between two samples of the model cannot be excluded. We wrote the criteria ourselves after seeing the planned films, an AI reviewer applied them, and only requirements shared by both conditions are scored, which leaves plan-specific details such as the turn angle unrewarded. The prompts differ in length and, for \emph{Cyber Hunt}, in language. Finally, the criteria do not measure narrative coherence, editing quality, or viewer preference, which matter for a film that a client must accept.

\section{Conclusion}
\label{sec:conclusion}

\SysName equips a video agent for commercial-grade production in two ways. Skills and Pipelines supply the craft that a brief leaves out, and approval-bound execution keeps the run tied to what a person reviewed. Together they leave three comparable records: the storyboard states what should happen, the contract records what the agent may send, and the footage shows which directions survived. In two paired cases the planned films met every brief criterion where direct generation missed five, all of them about motion over time, and the records traced an unscheduled cut to generation.

Building the system showed us where each kind of fix belongs. A missing pursuit in a storyboard calls for a planning change, and a discrepancy between the approved prompt and the outgoing request calls for a check before dispatch. When the two agree, a frame-level comparison locates the passage to regenerate. The present evidence is limited to two cases, and the next steps are larger paired sets with matched seeds and a control for prompt length, tests of recovery after provider timeouts, and an end-to-end check of editable delivery.

\clearpage
\begingroup
\setlength{\bibsep}{3pt}
\hyphenation{Video-Agent}
\providecommand{\doi}[1]{\mbox{doi:~\urlstyle{rm}\href{https://doi.org/#1}{\nolinkurl{#1}}}}
\markright{References}

\endgroup

\clearpage
\section*{Appendix Contents}
\markright{Appendix Contents}
\label{sec:appendix-contents}
\noindent
The appendix covers the implementation and its limits (A--F) and two earlier pilot comparisons (G).

\vspace{0.45cm}
\begingroup
\small
\setlength{\parskip}{2.5pt}

\appsectionline{app:scope}{Appendix A. System Scope and Runtime Surfaces}
\appsubsectionline{app:truth-labels}{A.1 Capability Boundary and Evidence Labels}
\appsubsectionline{app:runtime-surfaces}{A.2 Runtime Surfaces}
\appsubsectionline{app:information-flow}{A.3 End-to-End Information Flow}
\appsubsectionline{app:repository-map}{A.4 Repository Map}

\appsectionline{app:capabilities}{Appendix B. Capability and Workflow Catalog}
\appsubsectionline{app:atomic-capabilities}{B.1 Atomic Capabilities}
\appsubsectionline{app:composite-workflows}{B.2 Composite Workflows}
\appsubsectionline{app:composition-delivery}{B.3 Deterministic Composition and Delivery}
\appsubsectionline{app:web-workbench}{B.4 Web Workbench}

\appsectionline{app:skills}{Appendix C. Skill and Pipeline Inventory}
\appsubsectionline{app:skill-loading}{C.1 Skill Layers and Progressive Loading}
\appsubsectionline{app:knowledge-skills}{C.2 Core, Creative, and Meta Skills}
\appsubsectionline{app:theme-preference}{C.3 Theme and Preference Skills}
\appsubsectionline{app:director-integration}{C.4 Directors and Agent Integrations}
\appsubsectionline{app:pipeline-manifests}{C.5 Pipeline Manifests}

\appsectionline{app:tools}{Appendix D. Tools, Providers, and Contracts}
\appsubsectionline{app:tool-contracts}{D.1 MCP Tool Contracts}
\appsubsectionline{app:provider-routing}{D.2 Provider and Model Routing}
\appsubsectionline{app:async-lifecycle}{D.3 Asynchronous Execution Lifecycle}
\appsubsectionline{app:budget-records}{D.4 Budget and Decision Records}

\appsectionline{app:artifacts}{Appendix E. Artifacts, Approval, and Verification}
\appsubsectionline{app:artifact-family}{E.1 Canonical Artifact Family}
\appsubsectionline{app:approval-binding}{E.2 Approval Record and Contract Binding}
\appsubsectionline{app:checkpoint-resume}{E.3 Checkpoint, Resume, and Duplicate Protection}
\appsubsectionline{app:verification-commit}{E.4 Verification and Project Commit}

\appsectionline{app:deployment}{Appendix F. Deployment, Security, and Creator Use}
\appsubsectionline{app:install-preflight}{F.1 Installation and Preflight}
\appsubsectionline{app:entry-points}{F.2 User and Developer Entry Points}
\appsubsectionline{app:configuration}{F.3 Configuration and Secret Handling}
\appsubsectionline{app:security}{F.4 Isolation, Security, and Responsible Use}

\appsectionline{app:pilot}{Appendix G. Paired Pilot Cases}
\par\endgroup

\appendix

\section{System Scope and Runtime Surfaces}
\label{app:scope}

\subsection{Capability Boundary and Evidence Labels}
\label{app:truth-labels}

A capability is \emph{specified} when a Skill, schema, or Pipeline manifest defines its requirements and \emph{implemented} when a function, runner, or interface performs the operation. We label support as \emph{partial} when a required step depends on a particular provider, an optional component, or further integration. These labels describe implementation coverage. They do not measure success rates.

For example, the video runner freezes shot contracts and prompts in \path{shot_plan.json} before writing \path{storyboard_review.json}. It checks their hashes when the host returns the approved plan. To resume polling after a timeout, the runner or provider adapter also needs the job identifier and a way to query its~status.

\subsection{Runtime Surfaces}
\label{app:runtime-surfaces}

\Cref{tab:app-runtime-surfaces} distinguishes local run files, resumable service records and Web editing state. The available evidence depends on the interface.

\begin{table}[H]
\centering
\caption{Runtime interfaces, responsibilities, and limitations.}
\label{tab:app-runtime-surfaces}
\footnotesize
\begin{tabularx}{\textwidth}{@{\hspace{3pt}}P{3.67cm}P{3.93cm}L P{3.7cm}@{\hspace{3pt}}}
\toprule
\thd{Surface} & \thd{Primary responsibility} & \thd{Current evidence} & \thd{Boundary} \\
\midrule
External agent~runners & Load Skills, prepare review files, call tools, and log~results & Frozen shot contracts and hashes of expanded~prompts & The host conveys approval. Runtime options can affect references, audio, and~composition. \\
FastAPI~Plan--Act service & Stage planning, review, pause/resume, streaming, and MCP~dispatch & Saved stage state, review decisions, and execution~receipts & Resuming a session leaves remote job status to the~provider. \\
Web workbench & Projects, assets, timeline edits, preview, and browser~export & Saved media, tracks, export review, and delivery~report & Check the exported file against the reviewed~timeline. \\
MCP servers & Expose 33 functions for media tasks, indexing, and~localization & Registered functions and argument~schemas & Dependencies and provider access vary by~tool. \\
\bottomrule
\end{tabularx}
\end{table}

\subsection{End-to-End Information Flow}
\label{app:information-flow}

\Cref{tab:app-information-flow} describes the production protocol. The records available for a given run depend on the interface. For example, a direct run can deliver a rendered file and report without creating an editable~project.

\begin{table}[H]
\centering
\caption{Information required at each stage of the production protocol.}
\label{tab:app-information-flow}
\small
\begin{tabularx}{\textwidth}{@{\hspace{3pt}}P{3.1cm}P{3.55cm}P{4.05cm}L@{\hspace{3pt}}}
\toprule
\thd{Stage} & \thd{Consumes} & \thd{Produces} & \thd{Control point} \\
\midrule
Route and disclose & Request, media references, preferences, tool availability & Task class, Pipeline choice, loaded Skill record & Flag unsupported or ambiguous tasks before~planning \\
Plan and validate & Routed context and procedural knowledge & Brief, script/proposal, storyboard, shot plan, asset plan, validation record & Hard constraints and source assets remain explicit \\
Review and approve & Plan, frozen request, budget~limit & Decision for the reviewed plan~version & Material changes require a new~review \\
Execute and recover & Approved contract, tool registry, saved~state & Media, receipts, checkpoints and available job IDs & Check the request before dispatch and query known jobs before~retrying \\
Compose and verify & Assets, edit decisions, caption/audio plan, output profile & Render, quality evidence, retry or terminal state & Verification separates file validity from requirement satisfaction \\
Commit and deliver & Verified output and its production~records & Delivery report and, if requested, an editable~project & Link the render to its assets, approved requests, and edit~decisions \\
\bottomrule
\end{tabularx}
\end{table}

\subsection{Repository Map}
\label{app:repository-map}

\Cref{tab:app-repository-map} identifies the code and declarations behind the workflow. A reader tracing a shot can start with the runner in \path{scripts/}, follow its tool call, and compare the resulting files with the relevant schemas.

\begin{table}[H]
\centering
\caption{Repository locations relevant to the system specification.}
\label{tab:app-repository-map}
\small
\begin{tabularx}{\textwidth}{@{\hspace{3pt}}P{4.5cm}L@{\hspace{3pt}}}
\toprule
\thd{Path} & \thd{Role} \\
\midrule
\texttt{skills/} & Core tool contracts, creative and governance knowledge, themes, Pipeline directors, user preferences, and external-agent integration guidance \\
\texttt{pipeline\_defs/} & Seven YAML Pipeline manifests with stages, required Skills and artifacts, tool availability, review focus, success criteria, and declared checkpoints \\
\texttt{schemas/artifacts/}, \texttt{schemas/checkpoints/} & JSON Schemas for briefs, scripts, proposals, detailed storyboards, scene plans, asset manifests, edit decisions, delivery reports, and checkpoints \\
\texttt{univa/mcp\_tools/} & Registered tools for generating, editing, analyzing, indexing, tracking, and localizing media \\
\texttt{univa/utils/} & Provider adapters, media processing, Skill loading, Pipeline orchestration, budget accounting, and output formatting utilities \\
\texttt{scripts/} & Direct runners, service client, MCP setup, tool list and preflight~checks \\
\texttt{packages/remotion-compose/} & React/Remotion composition for controlled overlays and final packaging \\
\texttt{packages/video-export/} & Browser export engine, renderers, audio processing, and timeline~conversion \\
\texttt{apps/web/} & Project, asset, AI chat, timeline, preview, and export workbench \\
\bottomrule
\end{tabularx}
\end{table}

\clearpage
\section{Capability and Workflow Catalog}
\label{app:capabilities}

\subsection{Atomic Capabilities}
\label{app:atomic-capabilities}

\Cref{tab:app-atomic-tools} lists the 33 MCP tools registered across seven server modules. The set of tools available at runtime depends on provider access, installed models, and local dependencies.

\begingroup
\small
\setlength{\tabcolsep}{4pt}
\begin{table}[H]
\centering
\caption{Registered media tools, their operations and implementation limits. The first group covers video, image and audio production.}
\label{tab:app-atomic-tools}
\small
\begin{tabularx}{\linewidth}{@{\hspace{3pt}}P{2.65cm}P{5.20cm}P{3.50cm}L@{\hspace{3pt}}}
\toprule
\thd{Domain} & \thd{Tool} & \thd{User-facing operation} & \thd{Current status and boundary} \\
\midrule
Video generation & \path{plan_video_shots} & Plan shots, durations, continuity, transitions, and generation~prompts & Checks vary by entry~point \\
Video generation & \path{text2video_gen} & Generate video from~text & Requires a configured Ark or WaveSpeed~provider \\
Video generation & \path{image2video_gen} & Animate a reference~image & The provider may derive the aspect ratio from the~image \\
Video generation & \path{frame2frame_video_gen} & Bridge the first and last~frames & The current adapter requires WaveSpeed and both~frames \\
Video generation & \path{video_extension} & Continue from the last~frame & Returns the new clip. Joining it to the source is a separate~step \\
Video generation & \path{storyvideo_gen} & Generate characters, keyframes, and clips, then merge with optional~audio & Partial. Check for missing shots even if the merge~succeeds \\
Video generation & \path{entity2video} & Build a story from character or entity~references & Partial. Workflows vary in reference handling and identity~checks \\
Video generation & \path{merge2videos} & Join clips with cuts or crossfades and process~audio & Check the merged~output \\
Video generation & \path{remotion_compose_video} & Add approved captions, titles, overlays, branding, cards, and progress~indicators & Uses a fixed set of composition~templates \\
Image generation & \path{text2image_generate} & Generate and save an image~locally & Requires a configured Ark or WaveSpeed~provider \\
Image generation & \path{image2image_generate} & Edit one or more reference~images & Implemented. Controls vary by~model \\
Image generation & \path{sequential_image_gen} & Generate an ordered image~sequence & Partial. Sequence behavior varies by~provider \\
Audio & \path{plan_audio_for_video} & Plan music, effects, and voice~roles & Returns a plan for later~synthesis \\
Audio & \path{audio_gen} & Generate music, effects, or ambience for a target~duration & Requires a WaveSpeed audio~model \\
Audio & \path{speech_gen} & Generate speech with voice and prosody~controls & Requires a WaveSpeed speech~model \\
Audio & \path{generate_audio_assets_from_plan} & Generate planned audio in~batches & Partial. Check each item for~failure \\
Audio & \path{mux_audio_timeline} & Align, fade, mix, and mux audio with~video & Implemented with FFmpeg \\
\bottomrule
\end{tabularx}
\end{table}

\clearpage
\begin{table}[H]
\centering
\caption*{\textbf{Table~\ref{tab:app-atomic-tools} continued.} Tools for editing, understanding, tracking, indexing and localization.}
\small
\begin{tabularx}{\linewidth}{@{\hspace{3pt}}P{2.65cm}P{5.20cm}P{3.50cm}L@{\hspace{3pt}}}
\toprule
\thd{Domain} & \thd{Tool} & \thd{User-facing operation} & \thd{Current status and boundary} \\
\midrule
Video editing & \path{depth_modify} & Guide video edits by depth or~structure & Partial. Check depth preservation in the edited~frames \\
Video editing & \path{pose_reference} & Edit with a pose or motion~reference & Partial. Local runs need separate model~weights \\
Video editing & \path{style_transfer} & Restyle a source~video & Partial. Check identity and continuity across~frames \\
Video editing & \path{repainting} & Repaint selected video~content & Partial. Inspect other regions for unintended~changes \\
Understanding & \path{vision2text_gen} & Analyze images or sampled video~frames & Samples up to 16 frames uniformly by default. Indexing is~separate \\
Tracking & \path{video_referring_segmentation} & Segment and track a specified object in~video & Partial. Requires local weights and GPU~resources \\
Indexing & \path{index_video_media} & Index timed video segments and save~thumbnails & Requires local media~tools \\
Indexing & \path{update_video_index_segments} & Attach timed captions, transcripts, or~keywords & Uses supplied annotations \\
Indexing & \path{search_video_moments} & Search saved~annotations & Requires indexed text \\
Indexing & \path{get_video_moment} & Find a moment by time or~segment & Requires a local index \\
Localization & \path{transcribe_media} & Produce a timed~transcript & Requires a speech recognition~model \\
Localization & \path{translate_captions} & Translate timed text & Requires source cues and a configured translation~path \\
Localization & \path{prepare_localized_captions} & Prepare translated or bilingual~captions & Writes SubRip or WebVTT subtitles \\
Localization & \path{generate_localized_voiceover} & Synthesize a voice track & Requires reviewed text and a voice~provider \\
Localization & \path{render_localized_video} & Render subtitles and optional~voiceover & Requires rendering and audio~tools \\
Localization & \path{validate_localized_media} & Check the localized~output & Technical checks alone cannot assess translation~quality \\
\bottomrule
\end{tabularx}
\end{table}
\endgroup

The media index supports time-based retrieval over recorded captions, transcripts, and keywords. Indexing alone does not supply semantic annotations. Localization combines transcription, translation, caption preparation, optional voiceover, rendering, and checks. Each step depends on its inputs and available models.

\subsection{Composite Workflows}
\label{app:composite-workflows}

\Cref{tab:app-composite-workflows} maps production tasks to the operations they require. Each row describes how the components could be combined. The final column identifies steps that still need integration.

\clearpage
\begin{table}[!t]
\centering
\caption{Examples of production workflows, the operations they require, and integration limits of the available tools.}
\label{tab:app-composite-workflows}
\small
\begin{tabularx}{\textwidth}{@{\hspace{3pt}}P{3.25cm}P{6.7cm}L@{\hspace{3pt}}}
\toprule
\thd{Production task} & \thd{Operations} & \thd{Implementation limits} \\
\midrule
Narrative or mixed-media short & Plan scenes and keyframes, generate video from text or images, merge clips, add sound and captions, check the result & Partial. The runner can plan and merge clips. Sources and rendered content need separate review \\
Comic or anime action & Set style and character references, plan shots, generate keyframes and action, edit, add captions and sound effects & Partial. Theme guidance and entity references still require a continuity check across shots \\
Product advertisement & Plan product shots, add music, branding and a call to action, then check layouts at each aspect ratio & Partial. Remotion supports overlays. Each aspect ratio needs its own layout~check \\
Scientific or slide-based~explainer & Check facts, write a script, design diagrams, time narration and captions, compose and verify & The individual tools do not cover citation tracking, diagram production, and word-level timing together \\
Existing footage with a generative bridge & Inspect the endpoint frames, match motion and lighting, generate an intermediate clip, merge and check continuity & Individual frame and merge tools exist. There is no dedicated Pipeline or temporal validator \\
\bottomrule
\end{tabularx}
\end{table}

\subsection{Deterministic Composition and Delivery}
\label{app:composition-delivery}

The composition plan specifies clip order, timing, transitions, captions, audio, overlays, and output settings. Remotion provides templates for titles, lower thirds, badges, logos, progress bars, and captions. FFmpeg can merge clips, mix audio, and burn in ASS subtitles. If a Remotion render fails, the optional FFmpeg fallback can preserve subtitles while omitting other~overlays.

The direct runner records clip paths and tool results in its run directory. To continue editing in the Web workbench, the creator can import the clips into the project library and place them on the~timeline.

\subsection{Web Workbench}
\label{app:web-workbench}

The workbench stores project media separately from timeline tracks. Preview and export share the logic that selects visible layers at a given time. \Cref{tab:app-web-workbench} lists the editing operations and checks still needed for~export.

\begin{table}[!t]
\centering
\caption{Web workbench modules and current boundaries.}
\label{tab:app-web-workbench}
\small
\begin{tabularx}{\textwidth}{@{\hspace{3pt}}P{2.8cm}P{6.0cm}L@{\hspace{3pt}}}
\toprule
\thd{Module} & \thd{Implemented interaction} & \thd{Boundary} \\
\midrule
Projects & Create, search, sort, rename, duplicate, delete, bulk delete, and thumbnails & Access checks must cover the project and its stored media \\
Media library & Import local or generated files and save media and metadata by~project & Restrict file access to authorized paths and check file types and~sizes \\
Timeline & Multiple tracks, trim, split, snapping, ripple edits, mute, hide, replace, undo, redo, and~zoom & Verify clip positions, visibility, and timing in the exported~video \\
Audio & Waveforms, audio tracks, mute controls, and audio~separation & Separating audio creates a track that refers to the same media and mutes the source~clip \\
AI chat & Streamed messages, stage events, plan review, and generated-file~import & Resuming a reviewed stage requires the current plan version and continuation~token \\
Export & WebCodecs presets, export plan review, progress, and a downloadable delivery~record & The browser checks the plan before export. Inspect timing and audio in the encoded~file \\
Editing tools & Captions, stickers, effects, transitions, filters, adjustments, and freeze~frames & Moving clips apart can invalidate a transition. Check its placement after~editing \\
\bottomrule
\end{tabularx}
\end{table}

\section{Skill and Pipeline Inventory}
\label{app:skills}

\subsection{Skill Layers and Progressive Loading}
\label{app:skill-loading}

The six groups in \cref{tab:app-skill-layers} contain 99 Skill documents, excluding the index and user preferences. The service can load instructions by stage. By default, direct video runners combine fixed paths with task-specific matches. They save the selected files and their hashes, then use excerpts in the planning or analysis~prompt.

\begin{table}[!t]
\centering
\caption{Skill layers and enforcement boundaries.}
\label{tab:app-skill-layers}
\small
\begin{tabularx}{\textwidth}{@{\hspace{3pt}}P{3.0cm}P{1.55cm}P{5.6cm}L@{\hspace{3pt}}}
\toprule
\thd{Layer} & \thd{Count} & \thd{Responsibility} & \thd{Enforcement boundary} \\
\midrule
Core & 12 & Tool names, parameters, output policy, availability, failure shape, preflight, and saving rules & The runtime must validate concrete tool requests \\
Creative & 18 & Briefs, copy, styleframes, shot grammar, duration, continuity, material use, audio, captions, editing, and quality & Creative guidance informs the plan. Enforcement requires a separate~check \\
Meta & 23 & Routing, Plan/Act roles, clarification, review, approval, checkpoint, output, preference, and Pipeline protocols & The service enforces a subset of these procedures in code \\
Theme & 20 & Domain-specific visual, narrative, audio, and quality guidance & Matching a theme selects guidance without measuring visual consistency \\
Pipeline directors & 23 & Stage-specific producer and director instructions for seven manifests & The orchestrator loads stage instructions from the manifests \\
Agent integrations & 3 & Entry guidance for Codex, Claude Code, and other terminal-first agents & Integration instructions are local to the repository \\
\bottomrule
\end{tabularx}
\end{table}

\subsection{Core, Creative, and Meta Skills}
\label{app:knowledge-skills}

\begingroup\raggedright
\paragraph{Core Skills (12).}
\path{ark-video-reference-upload}, \path{audio-gen}, \path{ffmpeg-merge}, \path{localization}, \path{media-index}, \path{prompt-validator}, \path{remotion-compose}, \path{video-editing}, \path{video-tracking}, \path{video-understanding}, \path{wavespeed-image-gen}, and \path{wavespeed-video-gen}.

\paragraph{Creative Skills (18).}
\path{asset-generation}, \path{character-consistency}, \path{copywriting}, \path{creative-brief}, \path{creative-quality-gate}, \path{duration-planning}, \path{editing-strategy}, \path{energy-arc}, \path{material-matching}, \path{remotion-packaging}, \path{shot-breakdown}, \path{shot-planning}, \path{shot-recipe-library}, \path{story-video}, \path{styleframe-direction}, \path{transition-sound-caption}, \path{video-analysis}, and \path{video-gen-prompting}.

\paragraph{Meta Skills (23).}
\path{act-agent-protocol}, \path{artifact-provenance}, \path{chat-router}, \path{checkpoint-protocol}, \path{clarification-protocol}, \path{edit-pipeline}, \path{frontend-editor}, \path{generate-pipeline}, \path{help-to-make-user}, \path{intent-decomposer}, \path{media-review-gate}, \path{output-formatter}, \path{output-judge}, \path{pause-forhelp}, \path{pipeline-loader}, \path{plan-agent-protocol}, \path{quality-gate}, \path{reviewer}, \path{skill-creator}, \path{understand-pipeline}, \path{user-creator}, \path{user-maker}, and \path{user-preference-manager}.
\par\endgroup

For media creation and editing, the review protocol calls for a concrete request, validation, and a pause at \texttt{awaiting\_human}. Reference-sensitive generation requires research notes. Editing requires analysis of the source. The host conveys approval to direct runners. The service checks the plan before dispatch.

\subsection{Theme and Preference Skills}
\label{app:theme-preference}

\begin{table}[!t]
\centering
\caption{Names of the 20 Theme Skills available for domain-specific planning.}
\label{tab:app-theme-skills}
\small
\begin{tabularx}{\textwidth}{@{\hspace{3pt}}L L@{\hspace{3pt}}}
\toprule
\thd{Theme Skills 1--10} & \thd{Theme Skills 11--20} \\
\midrule
\texttt{adult-education-training} & \texttt{gaming-esports} \\
\texttt{automotive-mobility} & \texttt{medical-health} \\
\texttt{children-education} & \texttt{product-advertising} \\
\texttt{chinese-ink-guochao} & \texttt{real-estate-home} \\
\texttt{comic-style} & \texttt{realistic-human-closeup} \\
\texttt{corporate-promo} & \texttt{science-explainer} \\
\texttt{fashion-beauty} & \texttt{scifi-anime} \\
\texttt{festival-celebration} & \texttt{sports-fitness} \\
\texttt{finance-business} & \texttt{tech-product-review} \\
\texttt{food-cooking} & \texttt{travel-landscape} \\
\bottomrule
\end{tabularx}
\end{table}

The Theme Skills in \cref{tab:app-theme-skills} guide planning. Preferences specify tone, captions, providers and output defaults. The service can cache profiles from \path{skills/user/}. Shared deployments should isolate profiles, record which version guided each run and support revocation.

\subsection{Directors and Agent Integrations}
\label{app:director-integration}

\paragraph{Pipeline directors (23).}
The creative-proposal family provides \texttt{proposal}, \texttt{storyboard}, \texttt{generate}, \texttt{deliver}, and \texttt{executive-producer} directors. The story-video family provides \texttt{idea}, \texttt{script}, \texttt{scene-plan}, \texttt{asset}, \texttt{edit}, \texttt{compose}, and \texttt{executive-producer} directors. The video-edit family provides \texttt{analyze}, \texttt{proposal}, \texttt{execute}, and \texttt{executive-producer} directors. The video-understand family provides \texttt{analyze}, \texttt{present}, \texttt{refine}, and \texttt{executive-producer} directors. The remaining files are \path{pipelines/master/router}, \path{pipelines/localization/executive-producer}, and \path{pipelines/media-atomic/executive-producer}.

\paragraph{Agent integrations (3).}
\path{claude-code-univa-video-ops/SKILL.md}, \path{codex-univa-video-ops/SKILL.md}, and \path{univa-external-agent-bridge/SKILL.md} describe how external agents use the shared review protocol. Direct video runners support generation, analysis, and editing. The service provides authenticated sessions, streaming, durable pause and resume, and automatic recording of stage~artifacts.

\subsection{Pipeline Manifests}
\label{app:pipeline-manifests}

The seven YAML files in \path{pipeline_defs/} declare the stages, review points, and default budgets in \cref{tab:app-pipelines}. A direct runner can use the relevant Skills without invoking the service orchestrator. The budget in a manifest therefore describes a configuration choice for that workflow.

\begin{table}[!t]
\centering
\caption{Stages and default budgets for the seven Pipeline manifests.}
\label{tab:app-pipelines}
\footnotesize
\begin{tabularx}{\textwidth}{@{\hspace{3pt}}P{2.55cm}P{1.35cm}P{5.9cm}L@{\hspace{3pt}}}
\toprule
\thd{Pipeline} & \thd{Budget} & \thd{Stages} & \thd{Current boundary} \\
\midrule
\texttt{master} & \$1.50 & analyze, resolve, execute & The manifest also describes how to delegate subtasks \\
\texttt{media-atomic} & \$1.00 & analyze, proposal, confirm, execute, validate,~deliver & The manifest requires human confirmation before execution \\
\path{creative-proposal} & \$1.50 & proposal, selection, storyboard, confirm, generate, deliver & Selection and storyboard confirmation are distinct decisions \\
\texttt{story-video} & \$1.00 & idea, script, scene plan, assets, edit, compose & Stage approvals depend on the declared policy and the active executor \\
\texttt{video-edit} & \$0.50 & analyze, proposal, execute, review & The direct edit runner uses a separate proposal file \\
\path{video-understand} & \$0.15 & index, analyze, present, refine & Text retrieval requires timed annotations \\
\texttt{localization} & \$0.75 & preflight, transcribe, translate, confirm, voiceover, render, check localization, deliver & Voiceover and rendering depend on reviewed inputs and configured tools \\
\bottomrule
\end{tabularx}
\end{table}

\section{Tools, Providers, and Contracts}
\label{app:tools}

\subsection{MCP Tool Contracts}
\label{app:tool-contracts}

Core Skills document tool parameters, preflight requirements, return fields, and failure modes. For reviewed media requests, the service looks up each function by name, validates its arguments against the registered schema, and rejects unresolved references. It calls the function with the reviewed arguments and checks that reported output files exist and are~nonempty.

The default MCP configuration lists seven server modules for video generation, image generation, audio, editing, understanding, tracking, and localization. The setup script records the local interpreter and project paths. Its \texttt{-{}-cloud-only} option omits the understanding and tracking~modules.

\subsection{Provider and Model Routing}
\label{app:provider-routing}

Planning and acting models support multiple adapter families, including OpenAI-compatible endpoints, Anthropic, Azure, DashScope, DeepSeek, Gemini, and Groq. Media operations primarily route through configured Ark and WaveSpeed services, with additional provider-specific editing branches where present. \Cref{tab:app-provider-routing} lists selection criteria. Record the model version, parameters, seed if available, cost estimate, task identifier, fallback and output metadata.

\begin{table}[!t]
\centering
\caption{Criteria for selecting a media provider, with examples of the controls and limitations to review.}
\label{tab:app-provider-routing}
\small
\begin{tabularx}{\textwidth}{@{\hspace{3pt}}P{3.0cm}P{5.2cm}L@{\hspace{3pt}}}
\toprule
\thd{Dimension} & \thd{Required evidence} & \thd{Current boundary} \\
\midrule
Availability & Access status, region, quota, software dependencies, GPU memory, and local model~path & Local preflight checks do not test remote provider~access \\
Quality fit & Task type, reference control, identity and temporal behavior, audio support, and empirical examples & Configuration and prompts guide selection \\
Control surface & Duration, aspect ratio, seed, first/last/reference media, preservation fields, and audio policy & Controls differ by provider and tool \\
Cost and latency & Estimate, reservation, provider-reported usage, queue time, retries, and reconciliation & Cost records may combine estimates and provider-reported values \\
Reliability & Timeout, polling, task identity, retry eligibility, and ambiguity policy & Selected Ark requests support task reuse \\
Decision trace & Candidates, scores, selection reason, adapter changes, and fallback reason & No complete append-only decision log \\
\bottomrule
\end{tabularx}
\end{table}

\subsection{Asynchronous Execution Lifecycle}
\label{app:async-lifecycle}

The recovery protocol distinguishes the project run, the logical action in an approved contract, the local attempt, and the provider job. Each retry needs a new receipt that references the existing provider job, if any. A timeout after submission calls for reconciliation before another request can be justified.

The Ark video adapter stores one pending job per cache directory. On a retry, it compares the endpoint, model, prompt, image path, duration, and aspect ratio. It can resume polling a matching job, but treats records older than 15 minutes as stale and may submit a new request. The fingerprint identifies an image by path and does not detect changes to its~contents.

\subsection{Budget and Decision Records}
\label{app:budget-records}

Default workflow budgets range from \$0.15 for understanding to \$1.50 for master routing and creative proposals. These are configuration values. The budget tracker can record provider-reported costs when available and otherwise uses estimates. Reports should distinguish the two and link each charge to an attempt.

An append-only selection record should identify the candidates, availability checks, expected quality, required controls, estimated cost and latency, chosen provider, and reasons for any fallback. Under the protocol, a fallback that changes a reviewed field requires a revised contract and fresh~approval.

\section{Artifacts, Approval, and Verification}
\label{app:artifacts}

\subsection{Canonical Artifact Family}
\label{app:artifact-family}

\Cref{tab:app-artifact-schemas} lists nine artifact schemas and one checkpoint schema. The service assigns each stored artifact an identifier, a content hash, and a version number that increases within a project, job, and artifact type. Direct runners write their own plans, reviews, and reports. These local files can differ from the schemas and do not automatically enter the service's artifact~store.

\begin{table}[!t]
\centering
\caption{Repository schemas and their required top-level fields.}
\label{tab:app-artifact-schemas}
\small
\begin{tabularx}{\textwidth}{@{\hspace{3pt}}P{3.10cm}P{6.28cm}L@{\hspace{3pt}}}
\toprule
\thd{Schema} & \thd{Required fields} & \thd{Role} \\
\midrule
\texttt{brief} & \texttt{story\_theme}, \texttt{target\_duration\_seconds}, \texttt{target\_platform}, \texttt{visual\_style} & Describes the concept, duration, platform, visual style, and optional~constraints \\
\texttt{script} & \texttt{storyboard} & Describes characters, settings, shots, camera angles, and visual~style \\
\texttt{proposal} & \texttt{proposals} & Holds alternative creative directions \\
\texttt{proposals} & \texttt{proposals}, \texttt{generated\_at},~\texttt{user\_request\_summary} & Adds provenance for a proposal set \\
\texttt{storyboard\_detail} & \texttt{shots}, \texttt{total\_duration\_seconds}, \texttt{proposal\_id}, \texttt{generated\_at} & Binds the selected concept to timed shots and style anchors \\
\texttt{scene\_plan} & \texttt{shots} & Maps shots to keyframe prompts, characters, required assets, and~dependencies \\
\texttt{asset\_manifest} & \texttt{assets}, \texttt{generated\_at} & Links generated files to shots, with optional tool, prompt, and cost~details \\
\texttt{edit\_decisions} & \texttt{shots}, \texttt{total\_duration\_seconds} & Records clip order, paths, durations, transitions, pacing, and narrative~beats \\
\texttt{delivery\_report} & \texttt{output\_path}, \texttt{budget\_summary}, \texttt{pipeline\_name}, \texttt{completed\_at} & Links the output to its Pipeline, completion time, budget, and optional stage~breakdown \\
\texttt{checkpoint} & \texttt{pipeline}, \texttt{stage}, \texttt{status}, \texttt{timestamp},~\texttt{session\_id} & Records stage state, optional artifact path, cost snapshot, human approval, review summary, and metadata \\
\bottomrule
\end{tabularx}
\end{table}

\subsection{Approval Record and Contract Binding}
\label{app:approval-binding}

A review should identify the task, assets, prompt, output requirements, provider, estimated cost, and permitted fallback. The reviewer can approve, revise, or cancel. A change to a field fixed at review, such as a reference image or shot duration, requires fresh~approval.

The service computes \path{plan_version} as the SHA-256 digest of the serialized review document. Its resume endpoint checks this digest and the continuation token, then records the decision, version, reviewer input, and time. For media stages, the service executes a copy of the approved~plan.

The direct generation runner checks each frozen shot contract, expanded prompt, and the ordered set of hashes. Generation contract schema~1 and storyboard review schema~2 identify file formats, independently of the plan revision. The host conveys approval by supplying the reviewed plan. Command-line options can still supply missing image references or change audio and transitions. The edit runner checks the tool name against an allowlist and uses the proposal's~arguments.

\subsection{Checkpoint, Resume, and Duplicate Protection}
\label{app:checkpoint-resume}

A session identifier locates a paused workflow. A provider job identifier locates a particular submission. Resuming a session may leave the status of a paid call unresolved. \Cref{tab:app-checkpoint} separates these two responsibilities.

\begin{table}[!t]
\centering
\caption{Required checkpoint and continuation properties.}
\label{tab:app-checkpoint}
\small
\begin{tabularx}{\textwidth}{@{\hspace{3pt}}P{3.25cm}P{5.7cm}L@{\hspace{3pt}}}
\toprule
\thd{Property} & \thd{Required behavior} & \thd{Current evidence} \\
\midrule
Durability & Retain stage state, decisions, identifiers, and cost~records & The service saves stage state and budget in SQLite. Direct runners save local~files \\
Ownership & Bind a paused session to its owner and a valid continuation~token & The service checks the recorded owner, when present, and claims the session~atomically \\
State transitions & Accept only valid advances, revisions, retries, and~cancellations & The resume endpoint checks that the session is awaiting user~input \\
Idempotency & Distinguish a logical action from its attempts and reuse a known provider~job & The Ark adapter can reuse a recent matching job. Receipts identify individual~attempts \\
Resume validation & Recheck the decision, dependencies, tools, and~ownership & The service checks the review version and validates approved media tool~arguments \\
Failure reporting & Preserve completed assets and report the blocking~failure & The service rejects missing or empty output files on the approved media~path \\
\bottomrule
\end{tabularx}
\end{table}

\subsection{Verification and Project Commit}
\label{app:verification-commit}

The four verification levels in \cref{eq:verification} test different properties. A valid path and decodable container allow the media to be inspected. Stream metadata can establish duration, dimensions, and the presence of audio. Checking preservation of a logo or the position of subtitles requires inspecting the content. A project check additionally requires the assets and edit decisions to remain accessible. Subjective judgments, such as whether a transition feels natural, can supplement these checks.

A project commit links the rendered output to the assets, decisions, execution records, and checks that produced it. If registration fails after rendering, the output may remain available as a file. The delivery report should distinguish that state from successful delivery of an editable project.

\section{Deployment, Security, and Creator Use}
\label{app:deployment}

\subsection{Installation and Preflight}
\label{app:install-preflight}

The local setup assumes Python 3.10 or later, FFmpeg, and \texttt{ffprobe}. Run these commands from the repository root in a Unix shell. Configure the providers needed for the task before running the preflight~check.

\begin{tcolorbox}[colback=uvpaper,colframe=uvline,boxrule=0.5pt,arc=3pt]
\small\ttfamily
python -m venv .venv\par
source .venv/bin/activate\par
python -m pip install -r requirements.runtime.txt\par
python scripts/configure\_mcp\_servers.py\par
python scripts/preflight\_media\_runtime.py
\end{tcolorbox}

Preflight checks imports and configuration, then attempts a local merge. The report uses \path{LOCAL_PASS} for a successful merge and \path{READY_UNTIL_PROVIDER} for local readiness. It makes no remote provider~calls.

\subsection{User and Developer Entry Points}
\label{app:entry-points}

\begin{table}[!t]
\centering
\caption{Primary entry points and expected artifacts.}
\label{tab:app-entry-points}
\small
\begin{tabularx}{\textwidth}{@{\hspace{3pt}}P{5.76cm}P{3.77cm}L@{\hspace{3pt}}}
\toprule
\thd{Entry point} & \thd{Use} & \thd{Expected record} \\
\midrule
\texttt{scripts/codex\_video\_runner.py} & Prepare the storyboard for review and execute the approved plan & Research brief, Skill context, shot plan, validation, review, contract hashes, outputs, delivery report \\
\texttt{scripts/codex\_video\_task\_runner.py} & Run video understanding or approval-gated editing & Understanding plan/reports or edit proposal/review, result, and delivery report \\
\texttt{scripts/univa\_agent\_client.py} & Stream messages, inspect sessions, and resume a~Pipeline & Session and stage events, recovery file, and updated Pipeline~state \\
\texttt{python -m univa.univa\_server} & Start the FastAPI~service & Saved sessions, media plans, review decisions, stage artifacts, and~receipts \\
\texttt{apps/web} & Edit projects, review plans, preview, and export~video & Project media, timeline tracks, export plan, review, and delivery~report \\
\bottomrule
\end{tabularx}
\end{table}

Of the interfaces in \cref{tab:app-entry-points}, the generation runner pauses for storyboard review by default. The host then supplies the reviewed file using \texttt{-{}-approved-plan}. The runner checks the expanded prompts before generation. Repository guidance reserves automatic approval for controlled tests or explicit, recorded~pre-approval.

\subsection{Configuration and Secret Handling}
\label{app:configuration}

Runtime configuration identifies authentication policy, session timeout, MCP server configuration, prompt directories, Plan and Act model providers, model identifiers, base URLs, and optional proxy settings. Deployments should load provider keys from secret storage or environment variables and exclude them from committed configuration. Generated MCP configuration uses environment-specific executable and working-directory paths and must not be copied between machines without regeneration.

\subsection{Isolation, Security, and Responsible Use}
\label{app:security}

Traceability helps identify an asset and the decision that permitted its use. It cannot establish rights or consent. \Cref{tab:app-security} covers deployments where users share media, project state, or provider credentials.

\begin{table}[H]
\centering
\caption{Deployment considerations for shared projects.}
\label{tab:app-security}
\small
\begin{tabularx}{\textwidth}{@{\hspace{3pt}}P{4.25cm}L@{\hspace{3pt}}}
\toprule
\thd{Risk} & \thd{Recommended control} \\
\midrule
Credential exposure & Redact secrets and continuation tokens from logs and shared records. Rotate exposed credentials. \\
Unintended file access & Restrict reads and writes to authorized project locations and validate uploads. \\
Session confusion & Bind projects, sessions, and saved preferences to their owners. \\
Duplicate paid request & Reconcile a known provider job before retrying a submission. \\
Unlicensed or misleading~media & Check source rights, consent, privacy, and disclosure requirements. \\
Dependency licensing & Maintain a dependency inventory and review redistribution terms. \\
\bottomrule
\end{tabularx}
\end{table}

\clearpage
\section{Paired Pilot Cases}
\label{app:pilot}

For each brief, Seedance~2.0 (\texttt{doubao-seedance-2-0-260128}) produced one silent five-second clip per condition at $1280\times720$ and 24 frames per second. Seeds matched within pairs (bottle 271828, car 314159). An external agent used the Skills to plan each shot under benchmark authorization. No human review was recorded.

An AI reviewer inspected anonymous samples at five frames per second plus endpoints. We measured events on the originals (frames 0--120). \Cref{fig:pilot-cases} shows matched frames from each pair. \Cref{tab:pilot-checks} reports the five checks for each task.

\begingroup\setlength{\intextsep}{7pt}
\begin{figure}[H]
\centering
\begingroup
\setlength{\tabcolsep}{0pt}
\newcommand{\pilotframe}[1]{\includegraphics[width=.24\linewidth]{stills/#1.jpg}}
\footnotesize\sffamily
\begin{tabular*}{\linewidth}{@{\extracolsep{\fill}}cccc@{}}
\multicolumn{2}{@{}l}{\textbf{Bottle}\quad Opening and closing frames} &
\multicolumn{2}{l@{}}{\textbf{Toy car}\quad Midpoint and closing frames}\\[3pt]
\multicolumn{4}{@{}l@{}}{\condbar{condDirect}{\textbf{Direct generation}}{}}\\[3pt]
\pilotframe{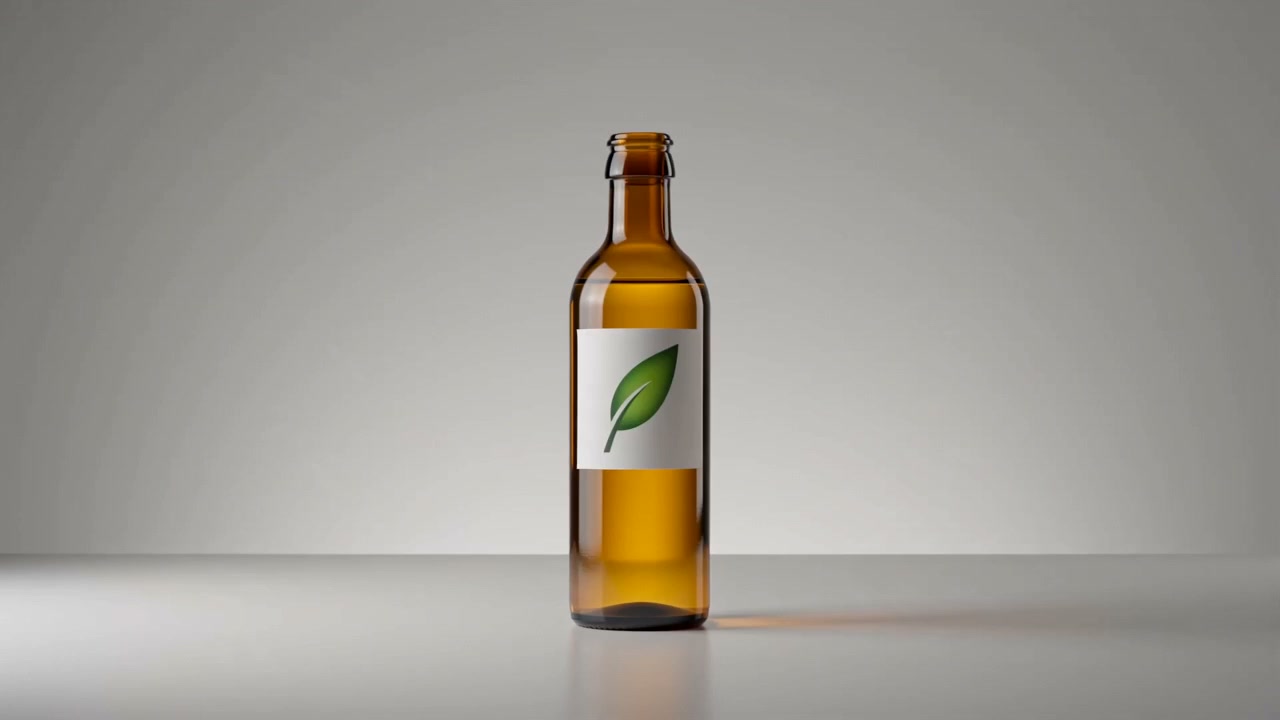}&\pilotframe{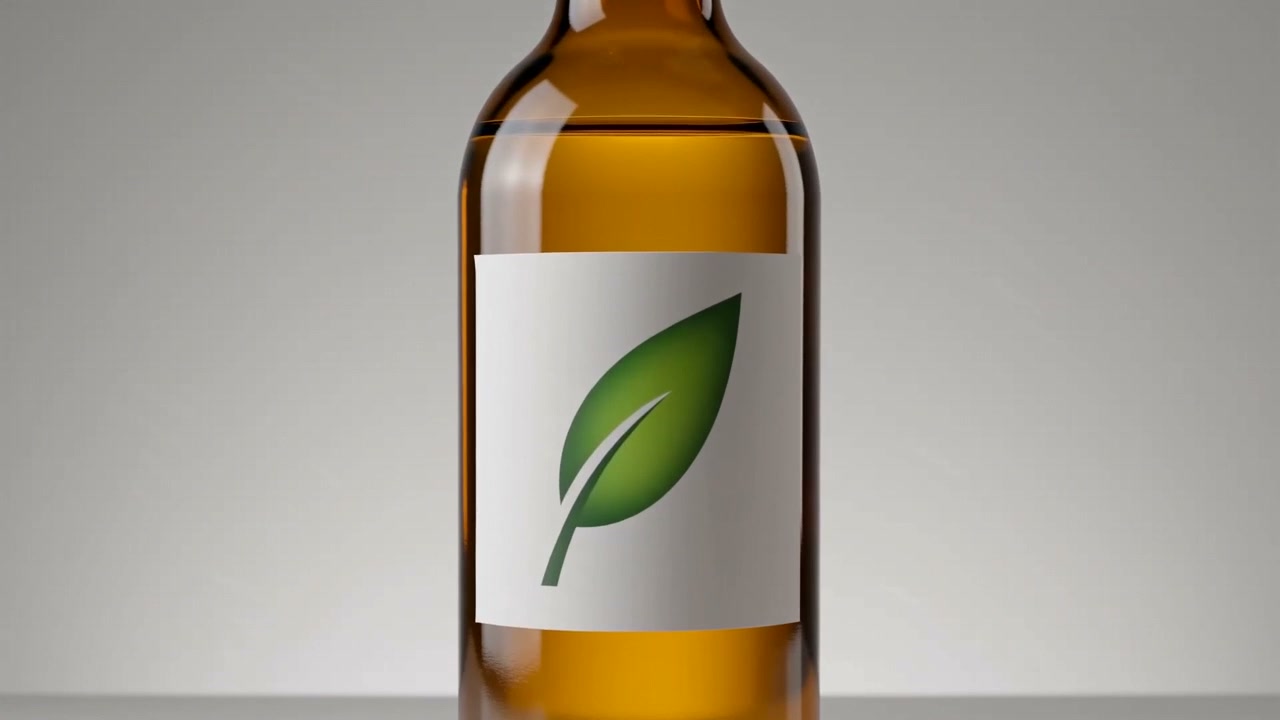}&\pilotframe{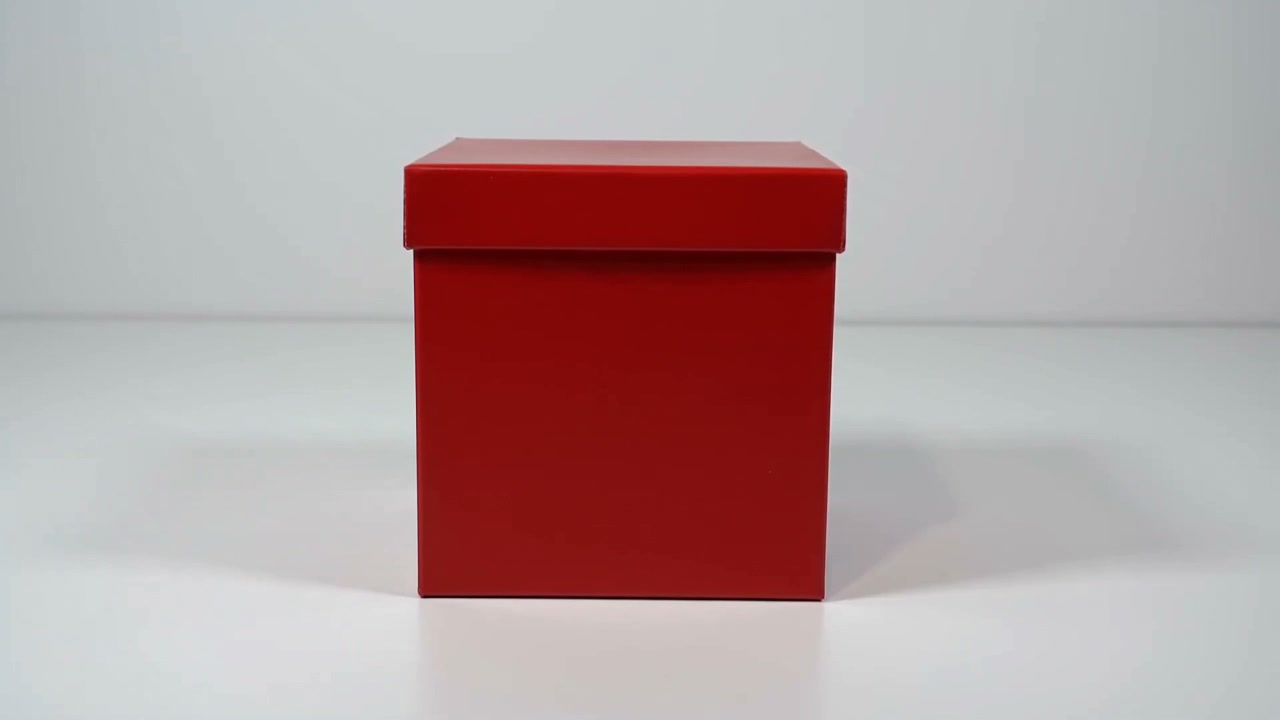}&\pilotframe{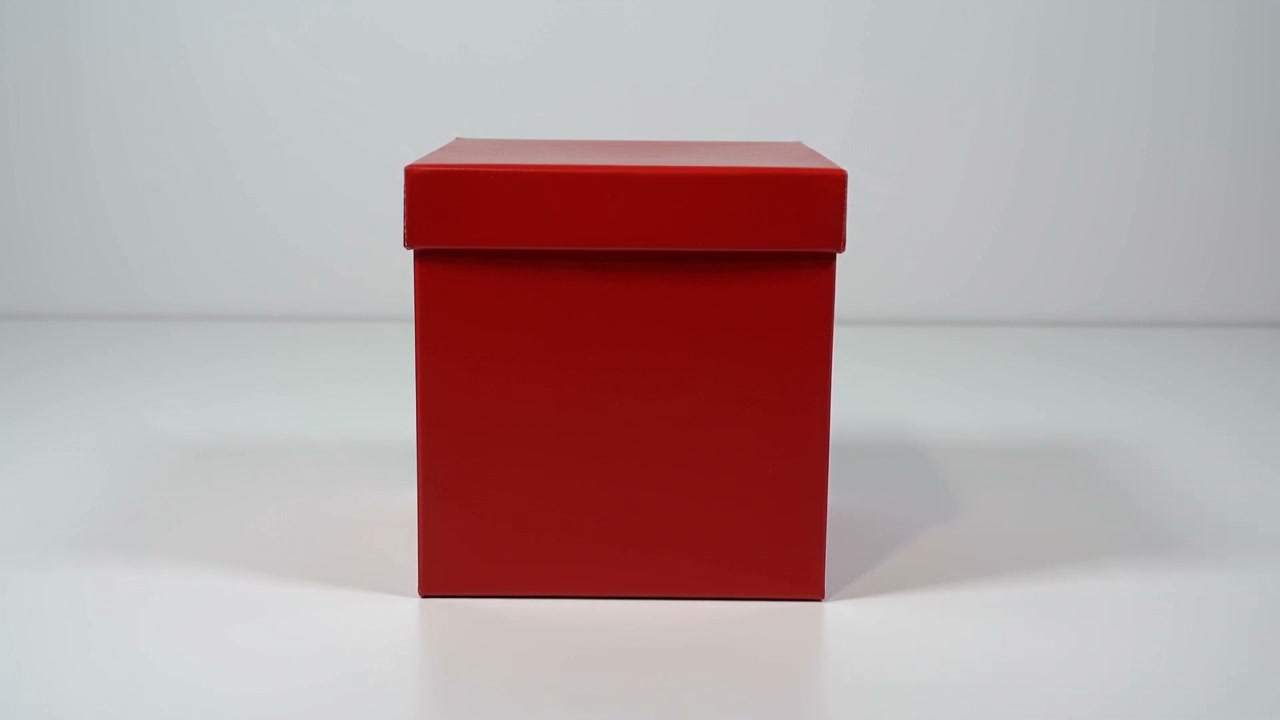}\\
69.3\% of frame height & Both ends cropped & Car behind box & Car out of view\\[6pt]
\multicolumn{4}{@{}l@{}}{\condbar{condSkill}{\textbf{UniVA-Skill}}{}}\\[3pt]
\pilotframe{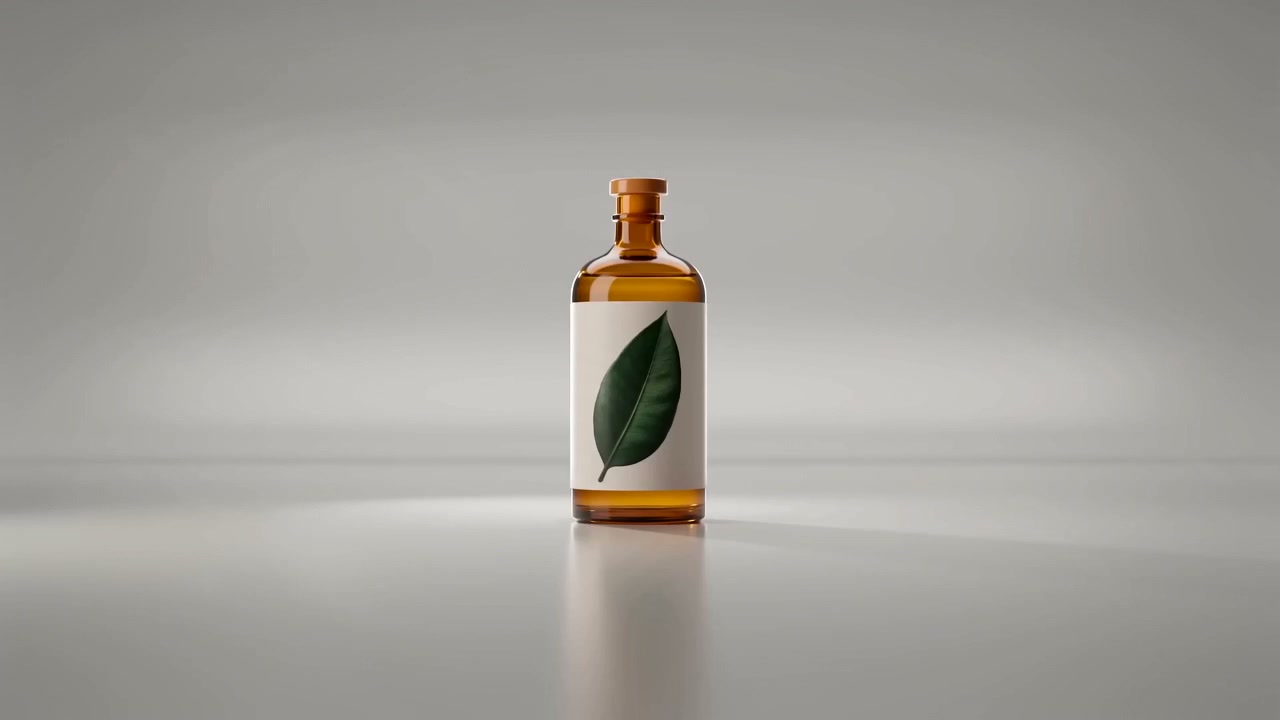}&\pilotframe{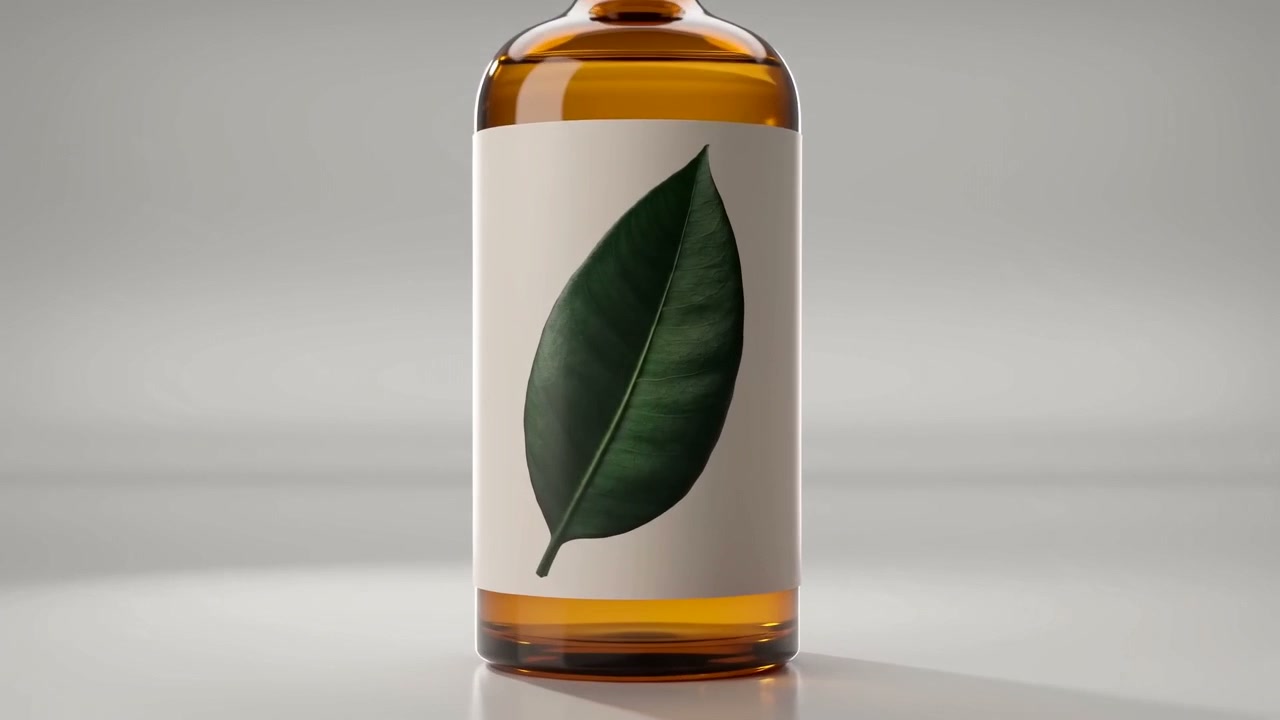}&\pilotframe{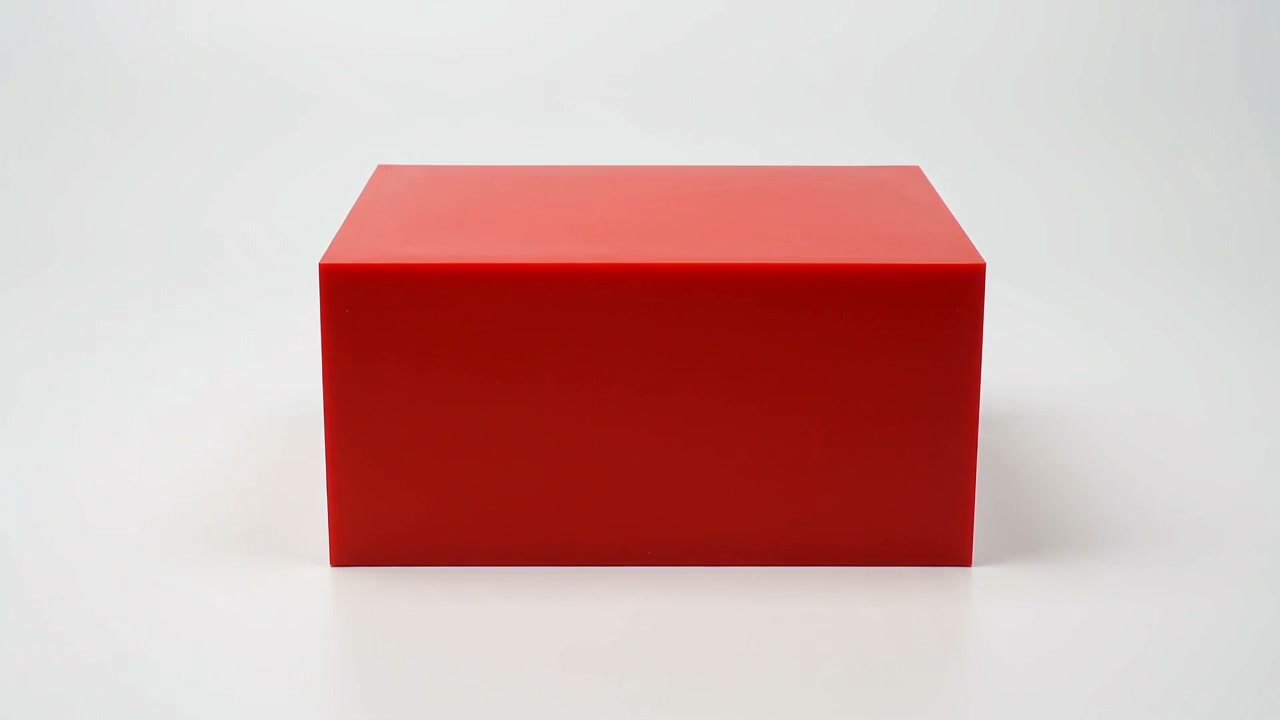}&\pilotframe{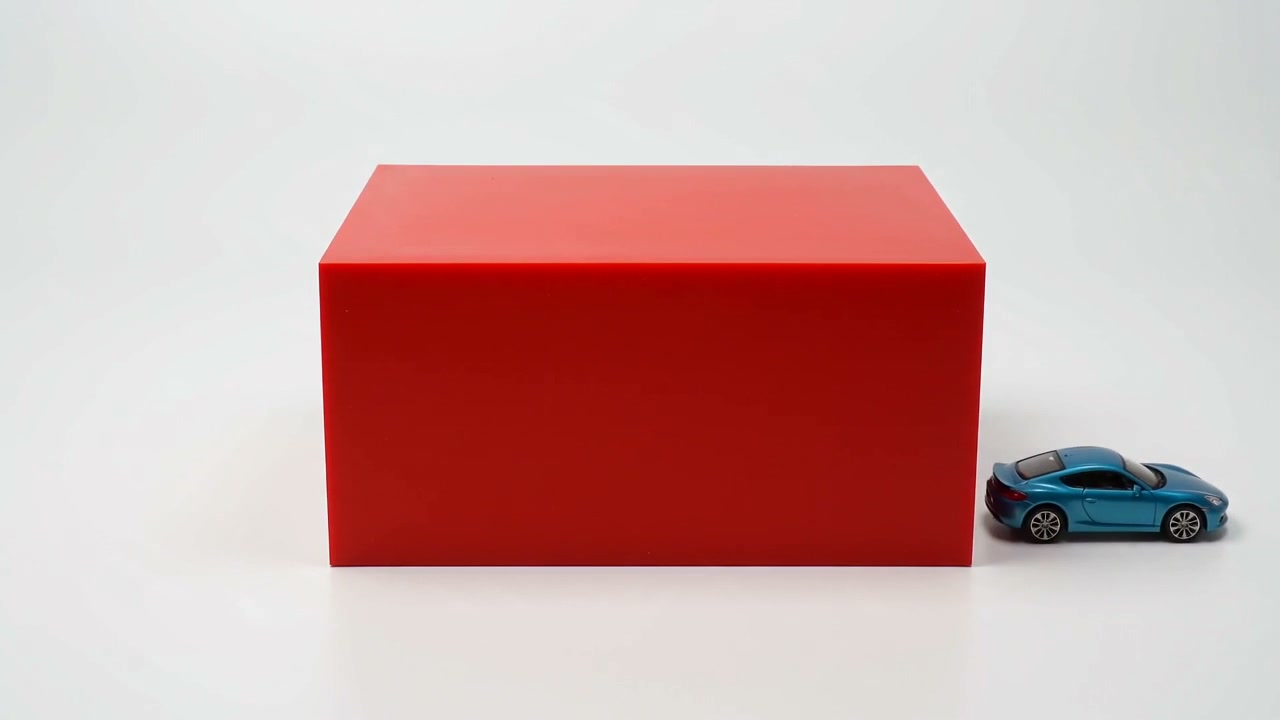}\\
48.2\% of frame height & Cap cropped & Car behind box & Car fully visible
\end{tabular*}
\endgroup

\caption{\textbf{Product framing and occlusion.} The bottle appears at 0 and 5\,s, the car scene at 2.5 and 5\,s. Both cars are hidden at the midpoint. Only one stays hidden for the required interval.}
\label{fig:pilot-cases}
\end{figure}

\begin{table}[H]
\centering
\caption{Binary pilot criteria for each five-second clip. A check earns one point only if every part holds. Width and height percentages refer to the full video frame.}
\label{tab:pilot-checks}
\footnotesize
\setlength{\tabcolsep}{4pt}
\renewcommand{\arraystretch}{1.13}
\begin{tabularx}{\linewidth}{@{\hspace{3pt}}Lrr@{\hspace{3pt}}}
\toprule
\thd{Requirement} & \thd{Direct} & \thd{UniVA-Skill}\\
\midrule
\textbf{Bottle \enspace Push in from 40\% to 70\% height} & \textbf{2/5} & \textbf{2/5}\\
One upright amber bottle throughout & 1 & 1\\
Green leaf recognizable on a front-facing white label throughout & 1 & 1\\
Uncropped throughout with horizontal center at 45--55\% of width & 0 & 0\\
Opening height within 35--45\% & 0 & 0\\
Continuous push-in without cuts, ending at 65--75\% height & 0 & 0\\
\textbf{Toy car \enspace Pass behind a stationary red box} & \textbf{2/5} & \textbf{4/5}\\
Complete blue car visible to the left in the opening frame & 0 & 0\\
Fixed view, opaque box centered at 45--55\% of width, drift at most 3\% & 1 & 1\\
Car fully hidden for at least 0.50\,s in an interval containing 2.50\,s & 0 & 1\\
Same-looking car reappears and is fully visible on the right at the end & 0 & 1\\
One car moves left to right without duplication or reversal & 1 & 1\\
\bottomrule
\end{tabularx}
\end{table}\endgroup

\noindent\textbf{Bottle.} Cap-to-base height excludes reflections. The openings measure 499 pixels in \emph{Direct} and 347 with \SysName, both above the 324-pixel limit. The bottle first touches the frame edge at frames 44 and 85, respectively. The leaf stays visible in both clips. The final frame crops both ends of the bottle in \emph{Direct} and only the cap in the planned clip.

\noindent\textbf{Toy car.} \emph{Direct} opens with no car in view. The planned film clips its rear. We count consecutive fully hidden frames around frame 60, including both endpoints. Frames 57--60 in \emph{Direct} give $4/24=0.167$\,s. Frames 37--68 in the planned film give $32/24=1.333$\,s. The difference is invisible in the midpoint stills alone.

\end{document}